\documentclass[10pt,twocolumn,letterpaper]{article}

\usepackage[pagenumbers]{cvpr}

\usepackage{cuted} %

\usepackage{currfile} %

\usepackage{caption} %

\definecolor{danicolor}{HTML}{8E24AA}
\newif\ifdraft
\draftfalse
\ifdraft
\newcommand{\dani}[1]{{\color{danicolor}[\textbf{Dani:} #1]}}

\newcommand{\dnew}[1]{{\color{danicolor}#1}}

\newcommand{\todo}[1]{{\color{red}#1}}
\newcommand{\TODO}[1]{\textbf{\color{red}[TODO: #1]}}
\newcommand{\chg}[1]{{\color{teal}#1}}

\newcommand{\mg}[1]{\textcolor{magenta}{\textbf{[MG:#1]}}}
\newcommand{\og}[1]{\textcolor{teal}{\textbf{[OG:#1]}}}
\newcommand{\dml}[1]{\textcolor{orange}{\textbf{[DML:#1]}}}
\newcommand{\ek}[1]{\textcolor{olive}{\textbf{[EK:#1]}}}

\else
\newcommand{\dani}[1]{}

\newcommand{\dnew}[1]{#1}

\newcommand{\todo}[1]{}
\newcommand{\TODO}[1]{}
\newcommand{\chg}[1]{#1}

\newcommand{\mg}[1]{}
\newcommand{\og}[1]{}
\newcommand{\dml}[1]{}
\newcommand{\ek}[1]{}
\fi

\newcommand{\fst}[1]{\textcolor{blue}{#1}}
\newcommand{\snd}[1]{\textcolor{red}{#1}}
\newcommand{\trd}[1]{\underline{#1}}
\usepackage{colortbl}
\newcolumntype{g}{>{\columncolor{green!8}}c}

\newcommand{\ours}{RigAttn}
\newcommand{\projecturl}{https://orgreenberg.github.io/RigAttention/}
\usepackage{refcount}
\makeatletter
\newcommand{\supplabel}[2]{\@namedef{supp@lut@#1}{#2}}
\supplabel{sec:suppl-baselines}{A}
\supplabel{sec:suppl-overlap}{B}
\supplabel{sec:suppl-nonuniform}{C}
\supplabel{sec:suppl-narrow}{D}
\supplabel{sec:suppl-plain-join}{E}
\supplabel{sec:suppl-beyond}{F}
\supplabel{sec:suppl-flux}{F.1}
\supplabel{sec:suppl-audio}{F.2}
\supplabel{sec:suppl-metrics}{G}
\supplabel{sec:suppl-user-study}{H}
\newcommand{\supp}[1]{supplementary Sec.~%
  \@ifundefined{r@#1}{%
    \@ifundefined{supp@lut@#1}%
      {\textbf{??}\PackageWarning{supp}{No supplement letter for #1}}%
      {\@nameuse{supp@lut@#1}}}%
  {\ref*{#1}%
    \edef\supp@real{\getrefnumber{#1}}\edef\supp@lut{\@nameuse{supp@lut@#1}}%
    \ifx\supp@real\supp@lut\else
      \PackageWarning{supp}{#1 is \supp@real\space in the supplement but \supp@lut\space in the table}\fi}}
\newcommand{\mainlabel}[3]{\@namedef{main@lut@#1}{#3}\@namedef{main@num@#1}{#2}}
\mainlabel{sec:transfer}{3.4}{Sec.~3.4}
\mainlabel{sec:nooverlap}{4.1}{Sec.~4.1}
\mainlabel{sec:ablations}{4.3}{Sec.~4.3}
\mainlabel{eq:placement}{3}{Eq.~(3)}
\mainlabel{tab:nooverlap}{1}{Tab.~1}
\mainlabel{tab:nuscenes}{2}{Tab.~2}
\mainlabel{tab:ablation}{3}{Tab.~3}
\mainlabel{fig:tradeoff}{4}{Fig.~4}
\DeclareRobustCommand{\mainref}[1]{main paper~%
  \@ifundefined{r@#1}{%
    \@ifundefined{main@lut@#1}%
      {\textbf{??}\PackageWarning{mainref}{No main-paper number for #1}}%
      {\@nameuse{main@lut@#1}}}%
  {\cref*{#1}%
    \edef\main@real{\getrefnumber{#1}}\edef\main@num{\@nameuse{main@num@#1}}%
    \ifx\main@real\main@num\else
      \PackageWarning{mainref}{#1 is \main@real\space in the main paper but \main@num\space in the table}\fi}}
\makeatother

\definecolor{cvprblue}{rgb}{0.21,0.49,0.74}
\usepackage[breaklinks,colorlinks,allcolors=cvprblue]{hyperref}
\hypersetup{pdftitle={Rig Attention: Training-Free Multi-Camera Video Generation},
  pdfauthor={Or Greenberg, Michael Green, Eran Kishon, Dan Levi, Dani Lischinski}}

\def\confName{CVPR}
\def\confYear{2027}

\title{Rig Attention: Training-Free Multi-Camera Video Generation}

\newcommand{\authorbox}[2]{\begin{minipage}[t]{#1\textwidth}\centering #2\end{minipage}}
\author{%
\authorbox{0.4}{Or Greenberg\\Hebrew University of Jerusalem\\GM AI Research}\hfill
\authorbox{0.4}{Dani Lischinski\\Hebrew University of Jerusalem\\\mbox{}}\\[3.4em]
\authorbox{0.31}{Michael Green\\GM AI Research}\hfill
\authorbox{0.31}{Eran Kishon\\GM AI Research}\hfill
\authorbox{0.31}{Dan Levi\\GM AI Research}}

\begin{document}
\maketitle
\begin{strip}
\centering
\includegraphics[width=0.93\textwidth]{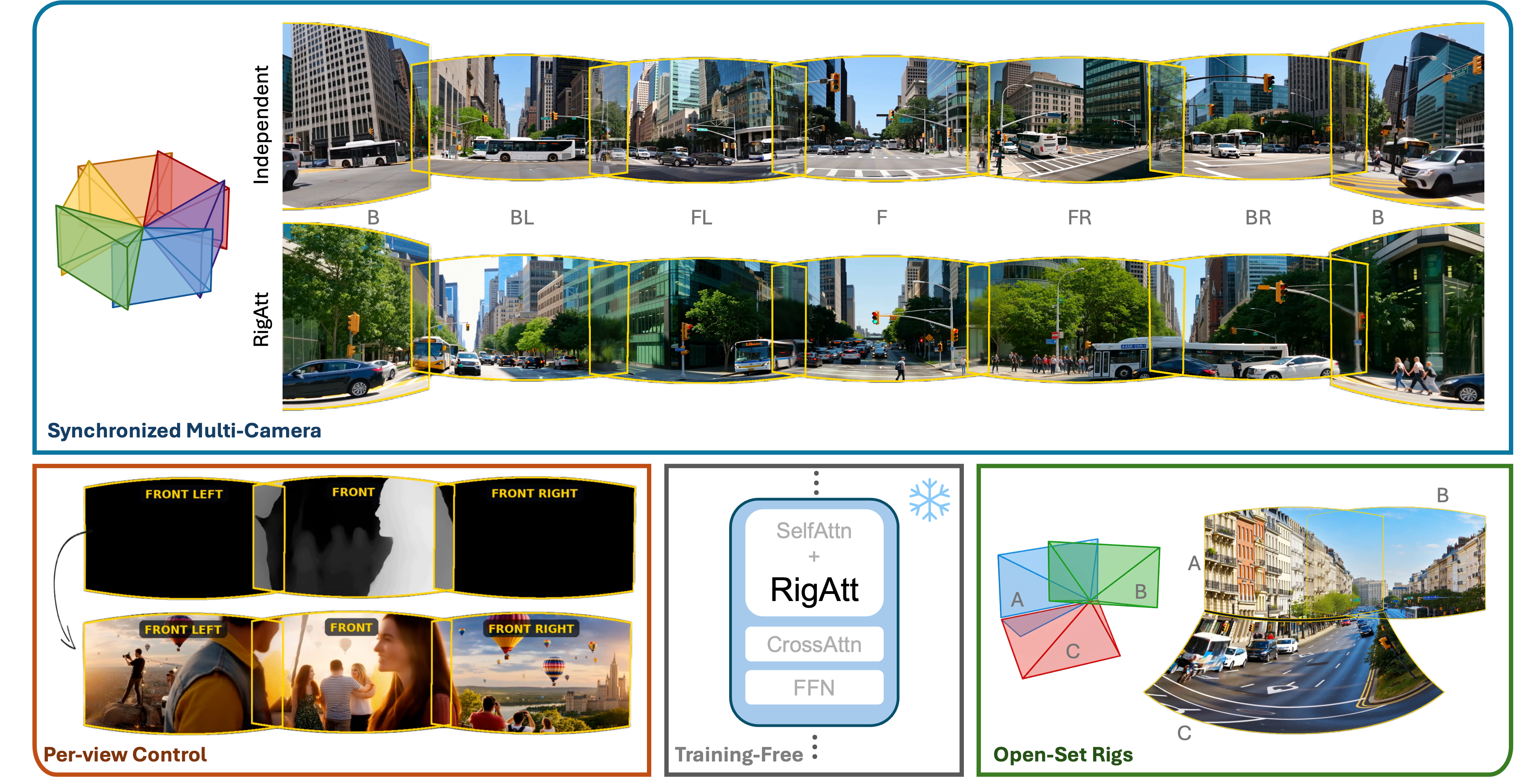}
\captionsetup{hypcap=false}
\captionof{figure}{\chg{\textbf{Rig Attention} turns a frozen video transformer into a synchronized multi-camera generator without training: each camera's self-attention also reads its neighbours' keys and values, placed where their rays fall in its own frame.
\emph{Open-set rigs:} the calibration is an input at inference, so any rig can be synchronized, even cameras that share no \chg{pixels}.
\emph{Per-view control:} each camera remains a full-resolution video with its own prompt or condition.}}
\captionsetup{hypcap=true}
\label{fig:teaser}
\end{strip}

\begin{abstract}
    Text-to-video diffusion models have no notion of a multi-camera rig: separate runs from one prompt yield unrelated scenes.
    \chg{Training-free methods trade cross-view consistency for per-view quality: panorama methods join the views at low per-view quality under one global condition, while overlap-editing methods align only the pixels that cameras share.}
    \chg{Shared attention across cameras, the standard training-free alternative, fails on RoPE-based video transformers: every camera uses the same positions, so a neighbour lands on top of the attending camera's frame and the views copy one another.}
    We introduce Rig Attention (\ours{}), a training-free mechanism that makes the camera calibration an input to generation.
    Each camera runs its own copy of the frozen model, and its self-attention also reads the tokens of neighbouring cameras, with their RoPE positions reassigned to where their rays fall in its own frame and continued past its borders.
    Each view thus remains a full-resolution video with its own prompt or condition, yet the views form one scene, even when the cameras share no pixels.
    On such a rig, \ours{} is the only method that joins the views while staying close to the backbone's per-view quality, and it ranks first overall, both on the metrics and in a user study.
    On nuScenes, it has the lowest cross-view error (MEt3R 0.306) of the tested automotive generators, all trained on that dataset, with competitive fidelity.
    Finally, we demonstrate that the mechanism also transfers to text-to-image and text-to-audio models.
    Code, videos and demos are on the project page, \expandafter\url\expandafter{\projecturl};
\end{abstract}
\section{Introduction}
\label{sec:intro}

\dnew{
A driving simulator must show the same street to every camera on the car at once; an immersive video must hold together as the viewer turns around; a live event is covered by several cameras filming the same moment.
Each of these calls for a camera \emph{rig}: a set of cameras with known intrinsics and relative poses that film one scene at the same time.
Text-to-video models~\cite{wan2025wan,hacohen2024ltx,chen2026sana} generate high-quality clips, but they have no notion of a rig: run separately for each camera, even with a shared prompt, they yield unrelated scenes.
Fine-tuning them for multi-camera generation requires synchronized multi-camera footage, which is scarce and specific to the rig that recorded it.
We therefore ask whether a frozen single-view model can, without any training, generate a set of \emph{rig-consistent} videos (\cref{fig:teaser}).
}

\dnew{
Existing methods for coupling views fall into three families.
\textit{Trained multi-view models} add synchronization modules fine-tuned on multi-view data~\cite{bai2024syncammaster,jiang2025dive,gao2025magicdrive,guo2025dist,mei2024dreamforge,zhao2025drivedreamer,chen2025unimlvg,opendwm}, and are bound to the rigs and domains they were trained on.
\textit{Panorama methods} generate the whole surround as one canvas and cut it into perspective views~\cite{hirschorn2026spherope,xia2025panowan,liu2025dynamicscaler,li2026cubecomposer}; in our experiments their views lose much of the backbone's per-view quality, and most of them accept a single condition for the whole scene.
\textit{Overlap-editing methods}~\cite{kim2024synctweedies,zheng2025lanpaint} keep the views separate and enforce consistency by editing the latents or pixels where adjacent views overlap; when the cameras share no pixels, they have nothing to act on and behave as independent cameras\chg{, and even where cameras overlap, agreement there does not make one scene (\cref{sec:nooverlap})}.}
\dnew{Training-free methods thus face a trade-off: a panorama canvas lets each view see content beyond its own borders, but at reduced per-view quality and with one condition, whereas generating each view separately keeps full resolution and per-view control, but aligns the views only where they overlap.
}

\dnew{
\chg{A more direct route is to couple the views during concurrent generation with \emph{shared attention}: each view's self-attention also reads the keys and values of its neighbours, which keep their own, native positions.
Shared attention is at the core of earlier training-free synchronization on U-Net image models~\cite{hertz2024stylealigned,tewel2024consistory,huang2025dreamcube}}, whose attention carries no explicit position and can therefore match tokens by content alone.
Modern video transformers such as Wan~\cite{wan2025wan} and LTX~\cite{hacohen2024ltx}, however, encode the time and image coordinates of every token with rotary positional embeddings (RoPE)~\cite{su2023roformer}.
\dnew{Because every camera generates on the same grid of positions, a neighbour's top-left token gets the same position as the top-left token of the camera that attends to it, and likewise for every other token. The neighbour is thus effectively superimposed on the camera's own frame: instead of one scene seen by several views, shared attention produces several copies of the same view} (\cref{sec:ablations}).
}

To resolve this, we propose Rig Attention (\ours{}), which spatially grounds the neighbours \chg{rather than sharing them at their native positions}. 
Under \ours{}, each camera operates its own copy of a frozen, pre-trained model. 
\dnew{Consider one camera, which we refer to as the \emph{reader}: in every transformer block and at every denoising step, its self-attention also \emph{reads} the keys and values of its neighbours.}
Crucially, we \chg{reassign} the RoPE of these neighbouring tokens to the coordinates where their rays fall in the reader's frame, continuing the grid past the reader's visible boundaries. 
To the reader, a neighbour \chg{appears as a continuation of its own image, which the model already knows how to process}. 
\dnew{Ray-based placement of keys has been used inside models trained for novel-view synthesis~\cite{xie2026urope,wu2026rayrope}, where it must account for scene depth.
For cameras that share an optical centre, or nearly so}\chg{ (\cref{sec:limitations})}\dnew{, placement depends on the calibration alone; \ours{} extends it past the frame borders and needs no training, added weights, or blending.}
\chg{Each camera is thus generated at full resolution and under its own condition, yet attends beyond its own field of view, even to cameras that share no pixels}\dnew{, resolving the trade-off above}.

We evaluate \ours{} on a frozen Wan2.2-A14B with 60 VBench prompts (\cref{sec:experiments}).
Each baseline family is built for one side of the trade-off, so we do not expect \ours{} to lead every metric, but to be the only method strong on both.
On a six-camera ring whose views share no pixels, overlap-editing methods collapse to independent cameras (seam correlation at most 0.266, against 0.264 for independent generation), and \dnew{the panorama methods join the views at much lower per-view quality: on the same backbone, the views of SpheRoPE, the panorama method rated best in our user study, reach a MUSIQ image quality of 0.431, against 0.644 for \ours{} and 0.702 for the unmodified model}.
\ours{} is the only method that does both (\cref{fig:tradeoff}): it joins the views (seam correlation 0.824) while staying close to the per-view quality of the unmodified backbone, and it has the best overall score both on the metrics and in a user study.
On nuScenes, given each camera's first frame and the calibration, it has the lowest cross-view error of the automotive generators we test, \dnew{although they are all trained on nuScenes and most also take future 3D boxes and maps; against OpenDWM with the same inputs as ours, it roughly halves FID}.
Beyond text-to-video backbones, the same mechanism, applied unchanged, joins the views of a text-to-image transformer and synchronizes two audio streams\dnew{ (\cref{sec:beyond})}.

\paragraph{Contributions.}
\begin{itemize}
\item \textbf{\ours{}}: \dnew{a training-free mechanism that turns a frozen video transformer into a multi-camera generator conditioned on the rig's calibration, keeping each view at full resolution and under its own condition}.
\item An evaluation on \chg{rigs} with and without overlap against overlap-editing, panorama, and trained baselines, showing that \ours{} balances the trade-off, and that it \chg{has the lowest cross-view error on nuScenes of the tested automotive generators, without training\dnew{ or layout inputs}}.
\item Evidence of architectural generality, demonstrating that the \ours{} mechanism \chg{applies unchanged} to text-to-image and text-to-audio transformers.
\end{itemize}
\section{\texorpdfstring{\chg{Related Work}}{Related Work}}
\label{sec:related}
\paragraph{Trained multi-view video generation.}
\chg{Most multi-camera generators learn cross-view consistency from multi-view data.
SynCamMaster trains a synchronization module on a frozen text-to-video backbone~\cite{bai2024syncammaster}, and DiVE inflates a video transformer's attention across cameras~\cite{jiang2025dive}.
Automotive generators such as MagicDrive-V2, DiST-4D, and OpenDWM train extensively on surround-view data, often conditioned on boxes, maps, or trajectories~\cite{gao2025magicdrive,guo2025dist,mei2024dreamforge,zhao2025drivedreamer,chen2025unimlvg,opendwm}.
These models are tied to the rigs and domains they were trained on; \ours{} instead takes the rig's calibration as an input to a frozen model, and we compare against them zero-shot (\cref{sec:nuscenes}).}

\paragraph{Panorama generation.}
\chg{Another line of work generates one equirectangular canvas and cuts perspective views from it~\cite{park2025spherediff,li2026cubecomposer}.
SpheRoPE maps the width axis of rotary positions to a spherical coordinate without training~\cite{hirschorn2026spherope}, PanoWan lifts Wan to $360^\circ$ video with a LoRA~\cite{xia2025panowan}, and DynamicScaler tiles shifting windows over the canvas~\cite{liu2025dynamicscaler}.
A canvas is seamless, but it takes one global condition, and each view cut from it uses only a fraction of the model's native resolution.
\ours{} avoids the canvas: each camera is a perspective video at the model's native resolution, with its own prompt or condition (\cref{sec:control}), and the rig need not close a sphere: it can be a partial ring, an irregular set of cameras (\supp{sec:suppl-nonuniform}), or cameras with unseen gaps between them (\supp{sec:suppl-narrow}).}

\paragraph{Training-free synchronization in the overlap.}
\chg{Other training-free methods edit the regions where views overlap: SyncTweedies averages the views' denoised estimates along shared rays~\cite{kim2024synctweedies}, and LanPaint, an inpainting sampler, fills each view's overlap from its neighbour~\cite{zheng2025lanpaint}.
Both constrain only the pixels that neighbours share, so they cannot couple cameras without shared rays, and past the overlap each view remains an independent sample of the prompt (\supp{sec:suppl-overlap}).
Warp-based methods such as Zero4D render new views from a video and estimated depth~\cite{park2025zero4d}, which addresses novel view synthesis rather than rig generation.}

\paragraph{Cross-view attention without training.}
\chg{DreamCube joins the faces of a cube map in one attention pass and synchronizes their convolution padding and normalization~\cite{huang2025dreamcube}, a technique also applied to SANA, whose attention has no positional encoding~\cite{xie2025sana}; ConsiStory shares a subject's tokens across images~\cite{tewel2024consistory}, Text2Video-Zero lets every frame attend to the first~\cite{khachatryan2023text2videozero}, and FrozenDrive joins six cameras in a frozen image U-Net, around which it trains a ControlNet~\cite{jeong2026frozendrive}.
Their attention matches tokens by content alone; in a RoPE video transformer, shared attention copies one view into every camera (\cref{sec:intro}; \supp{sec:suppl-plain-join}), which \ours{} avoids by placing the neighbours' keys.}

\paragraph{Camera geometry in positional encodings.}
\chg{Many works put camera geometry into positional encodings, all with training: GTA applies relative camera transforms in attention~\cite{miyato2024gta}, PRoPE encodes the relative frustum~\cite{li2026cameras}, RayRoPE represents each patch as a ray with a learned depth~\cite{wu2026rayrope}, and ReRoPE and ViewRoPE fine-tune a video model with poses or rays in its RoPE~\cite{li2026rerope,xiang2026geometry}.
Closest to our placement is URoPE~\cite{xie2026urope}, which projects each key's ray, at a few fixed depths, into the query image and applies RoPE there, in models trained with it for novel view synthesis, perception, and camera control; inside the overlap, our placement is its single-depth case at infinity.
We show that a frozen video model, whose RoPE has only seen single-view grids, already reads projected positions as correspondences, and since projection alone cannot couple cameras that share no rays, we continue the neighbour's grid past the reader's edge (\cref{tab:nooverlap}).
SpheRoPE is the only other training-free edit of RoPE, and it builds one panoramic canvas rather than coupling perspective cameras~\cite{hirschorn2026spherope}.}

\section{Method}
\label{sec:method}

\begin{figure*}[t]
  \centering
  \includegraphics[width=\linewidth]{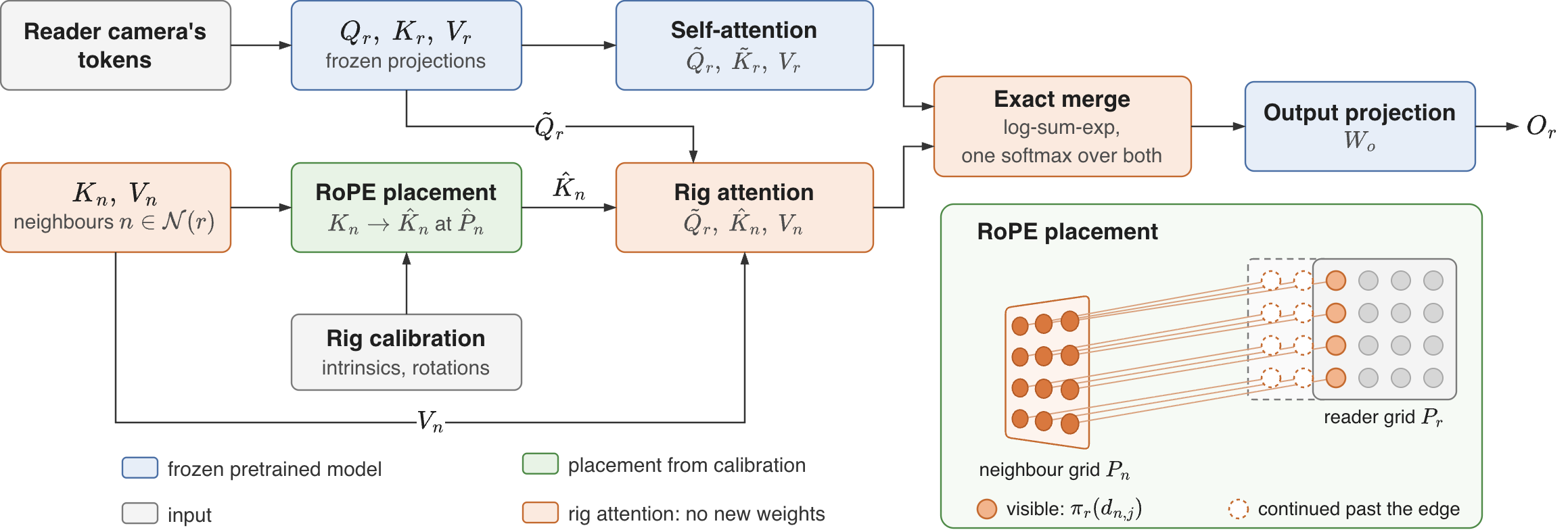}
  \caption{\textbf{Rig Attention within a single self-attention layer.}
  Each camera operates an independent copy of the frozen model.
  The reader's queries $Q_r$ attend to the reader's own keys and values $K_r, V_r$ and, in a second call, to the keys and values $K_n, V_n$ of adjacent cameras.
  The neighbours' keys are re-tagged with the rotary positions corresponding to where their rays fall in the reader's frame, computed directly from the rig calibration. 
  This projected grid continues past the reader's visual edge (inset).
  The two attention calls are merged exactly via their log-sum-exp, introducing no learned parameters.
  This mechanism replaces self-attention in every block, at every denoising step.}
  \label{fig:architecture}
\end{figure*}

A camera rig is a set of synchronized cameras with known intrinsics and orientations. 
We assume the cameras share an optical centre, or nearly so\chg{ (\cref{sec:limitations})}: a pixel's content is then fixed by its ray direction alone (\cref{sec:limitations}).
Each camera $r$ attends to a chosen set of neighbours $\mathcal{N}(r)$, \eg its two adjacent cameras on a ring.
Every camera runs its own copy of a frozen video diffusion transformer, initializes its own Gaussian noise, and is denoised as a separate sample.
Rig Attention modifies only the self-attention mechanism (\cref{fig:architecture}): the reader additionally attends to the keys and values of its neighbours (\cref{sec:rigatt}), but only after their spatial positions are projected to where their visual content belongs within the reader's frame (\cref{sec:placement}).
This approach requires no additional parameters and does not average or overwrite any latent values.

\subsection{Preliminaries: Rotary Self-Attention}
\label{sec:prelim}
Modern video transformers such as Wan2.2~\cite{wan2025wan} patchify the video latent into tokens across an $f{\times}h{\times}w$ grid. Each token $i$ is assigned a coordinate $p_i = (t_i, y_i, x_i)$ representing its frame, row, and column.
The self-attention mechanism encodes these coordinates using rotary positional embeddings (RoPE)~\cite{su2023roformer}: queries and keys are rotated by a block-diagonal matrix $\mathcal{R}_{p}$ whose frequency bands are partitioned across the three axes.
Because rotations are composable, the attention logit between query $i$ and key $j$ depends on their positions only through the offset $p_j - p_i$.

\begin{equation}
  \ell_{ij}
  = \frac{\big(\mathcal{R}_{p_i} q_i\big)^{\!\top}\big(\mathcal{R}_{p_j} k_j\big)}{\sqrt{d}}
  = \frac{q_i^{\top}\,\mathcal{R}_{p_j - p_i}\,k_j}{\sqrt{d}} .
  \label{eq:rope}
\end{equation}

Consequently, a key's positional tag provides the model with its \chg{only explicit spatial signal} relative to the query. 
Rig Attention exploits this property to inject geometric awareness without structural changes to the network.

\subsection{Rig Attention Formulation}
\label{sec:rigatt}

Consider a self-attention layer for camera $r$. Let $Q_r, K_r, V_r$ denote its native queries, keys, and values at positions $P_r$, and let $K_{\mathcal N}, V_{\mathcal N}$ be the keys and values of all its neighbours $n \in \mathcal{N}(r)$, concatenated, at the same layer and denoising step.
The reader attends to both its own and its neighbours' tokens within a single softmax operation:
\begin{equation}
  O_r = \operatorname{softmax}\!\left(
    \frac{\tilde Q_r\,\big[\,\tilde K_r;\ \hat K_{\mathcal N}\,\big]^{\!\top}}{\sqrt{d}}
  \right)\big[\,V_r;\ V_{\mathcal N}\,\big],
  \label{eq:rigatt}
\end{equation}
where $\tilde Q_r = \mathcal{R}_{P_r}(Q_r)$ and $\tilde K_r = \mathcal{R}_{P_r}(K_r)$ are rotated according to the reader's native positions, and $\hat K_{\mathcal N} = \mathcal{R}_{\hat P_{\mathcal N}}(K_{\mathcal N})$ is rotated at the placed positions $\hat P_{\mathcal N}$, the $\hat p_{n,j}$ of \cref{eq:placement}. The operator $[\,\cdot\,;\,\cdot\,]$ denotes token concatenation.
Only the neighbour keys are re-tagged; queries and values are unchanged.
We compute \cref{eq:rigatt} via two flash-attention calls over the reader's own tokens and over the neighbours', merged exactly by their log-sum-exps~\cite{liu2023ringattention}, with no learned gating, bias, or temperature.
Text cross-attention and feed-forward layers are untouched, so each camera can follow its own prompt.

\subsection{Placement}
\label{sec:placement}

Placement tags each neighbour token with the position in the reader's grid where its content belongs.
Because the cameras share a centre (\cref{sec:method}), this position depends only on their relative rotation; it is exact for a shared centre and approximate for a nearby one.
All cameras share the $f{\times}h{\times}w$ token grid of \cref{sec:prelim}.
Token $j$ of neighbour $n$ has the native position $p_{n,j} = (t_j, \mathbf{u}_{n,j})$, where $\mathbf{u}_{n,j}$ is its integer row and column in $n$'s own grid, and the ray $\mathbf{d}_{n,j}$ through its centre, from $n$'s calibration at frame~0.
Let $\pi_r(\mathbf{d})$ be the fractional row and column at which a ray $\mathbf{d}$ falls in the reader's grid, possibly outside it.
When $r$ reads $n$, each neighbour token keeps its frame index, $\hat p_{n,j} = (t_j, \hat{\mathbf{u}}_{n,j})$, and is placed in the reader's grid (we omit the dependence on $r$) at
\begin{equation}
  \hat{\mathbf{u}}_{n,j} =
  \begin{cases}
    \pi_r(\mathbf{d}_{n,j}), & j \in \mathcal{I}_n,\\[2pt]
    \pi_r(\mathbf{d}_{n,m}) + \mathbf{u}_{n,j} - \mathbf{u}_{n,m}, & \text{otherwise},
  \end{cases}
  \label{eq:placement}
\end{equation}
where $\mathcal{I}_n$ holds the tokens whose rays fall inside the reader's grid (with a margin of two tokens), and $m$ is the token of $\mathcal{I}_n$ nearest to $j$ in $n$'s grid.
\textbf{Inside}, a token sits at its projection, so content that both cameras see receives the same position in both.
\textbf{Outside}, where the projection grows distorted, a token keeps its offset from the anchor $m$, so the neighbour's grid continues rigidly past the reader's edge, as the rest of a wider image would.
\textbf{Without overlap} ($\mathcal{I}_n = \emptyset$), every token is shifted by one offset, the median of $\pi_r(\mathbf{d}_{n,j}) - \mathbf{u}_{n,j}$ over the neighbour's tokens nearest the reader's edge, which places the neighbour beside the reader at an offset set by the angle between the views.
\chg{Per-token placement thus differs from one rigid shift only inside the overlap: outside it, each token takes the shift of its nearest overlap token, and without overlap the whole neighbour takes one shift.}
Placing neighbours past the reader's edge, and not only in the overlap, is what lets \ours{} couple cameras that share no pixels; without placement, the views copy one another (\cref{sec:ablations} and \supp{sec:suppl-plain-join}).

\subsection{Generalization to Other Modalities}
\label{sec:transfer}

The Rig Attention mechanism requires only a transformer backbone that tags tokens with composable relative positional encodings, enabling it to be applied beyond video.
When applied to a text-to-image architecture such as FLUX.1~\cite{flux2024, greenberg2025demystifying}, the positional vectors contain only spatial rows and columns. 
Consequently, \cref{eq:placement} applies directly to the image tokens with the temporal axis removed; text tokens are not exchanged across views.
Similarly, for synchronizing two audio streams (\chg{\eg} the audio branch of LTX-2.3~\cite{hacohen2026ltx}), the positional encodings are 1D temporal coordinates. 
Because both streams cover the same time span, placement is the identity on the temporal axis, and \cref{eq:rigatt} applies directly with $\hat P_{\mathcal N} = P_{\mathcal N}$. 
We demonstrate these modality adaptations in \cref{sec:beyond}.
\providecommand{\tbd}{\textcolor{orange}{?}}
\providecommand{\figplaceholder}[3]{\fbox{\parbox[c][#2][c]{\dimexpr#1-2\fboxsep-2\fboxrule\relax}{\centering\small\textcolor{red}{#3}}}}

\section{Experiments}
\label{sec:experiments}

\begin{table*}[t]
  \centering
  \caption{\textbf{No-overlap rig, 60 VBench prompts.} User study: mean rating from 1 to 5 for cross-view consistency (Cons.) and per-view quality (Qual.), by 20 raters and by two AI raters, Claude Opus 5.5 and GPT-6.1 (shown as Opus\,/\,GPT, each ranked on its own). Each baseline family leads one group of columns; \chg{`Overall'} rewards doing well on all of them. Stock (independent cameras) bounds per-view quality from above and is not a rig method, so it is not ranked. $^\dagger$~fine-tuned. \fst{Best}, \snd{second}, \trd{third}.}
  \label{tab:nooverlap}
  \small
  \setlength{\tabcolsep}{3.5pt}
  \resizebox{\textwidth}{!}{%
  \begin{tabular}{l cc cc c g ccg ccg}
    \toprule
    & \multicolumn{2}{c}{Seams} & \multicolumn{2}{c}{Per-view quality} & Text & & \multicolumn{3}{c}{User study, 20 raters} & \multicolumn{3}{c}{AI raters, Opus\,/\,GPT} \\
    \cmidrule(lr){2-3}\cmidrule(lr){4-5}\cmidrule(lr){6-6}\cmidrule(lr){8-10}\cmidrule(lr){11-13}
    Method & Corr.$\uparrow$ & Grad.$\uparrow$ & MUSIQ$\uparrow$ & CLIP-IQA+$\uparrow$ & CLIP$\uparrow$ & Overall$\uparrow$ & Cons.$\uparrow$ & Qual.$\uparrow$ & Overall$\uparrow$ & Cons.$\uparrow$ & Qual.$\uparrow$ & Overall$\uparrow$ \\
    \midrule
    \textit{Stock} & \textit{0.264} & \textit{0.005} & \textit{0.702} & \textit{0.656} & \textit{0.239} & -- & -- & -- & -- & -- & -- & -- \\
    \midrule
    \multicolumn{6}{l}{\textit{Panorama canvas}} & & & & & & & \\
    SpheRoPE~\cite{hirschorn2026spherope} & 0.821 & \snd{0.628} & 0.431 & 0.362 & 0.215 & 0.58 & \fst{4.07} & 3.01 & \snd{0.72} & \trd{3.48}\,/\,\snd{4.87} & 2.88\,/\,2.80 & \snd{0.69}\,/\,\snd{0.75} \\
    SphereDiff~\cite{park2025spherediff} & \snd{0.883} & 0.550 & 0.319 & 0.316 & 0.180 & 0.31 & 2.34 & 1.87 & 0.15 & 3.17\,/\,2.40 & 1.37\,/\,1.07 & 0.37\,/\,0.17 \\
    PanoWan$^\dagger$~\cite{xia2025panowan} & \fst{0.933} & \fst{0.686} & 0.324 & 0.276 & 0.209 & 0.50 & \trd{3.63} & 2.28 & 0.49 & \fst{3.57}\,/\,\fst{4.88} & 2.20\,/\,1.88 & \trd{0.62}\,/\,\trd{0.62} \\
    CubeComposer$^\dagger$~\cite{li2026cubecomposer} & \trd{0.861} & \trd{0.583} & 0.476 & 0.390 & 0.217 & 0.62 & 2.95 & 2.61 & 0.42 & 2.43\,/\,2.98 & 2.72\,/\,2.18 & 0.34\,/\,0.41 \\
    \multicolumn{6}{l}{\textit{Overlap editing}} & & & & & & & \\
    SyncTweedies~\cite{kim2024synctweedies} & 0.237 & 0.001 & \fst{0.718} & \fst{0.662} & \snd{0.237} & \trd{0.68} & 1.63 & \fst{4.42} & \trd{0.51} & 1.98\,/\,1.08 & \fst{4.82}\,/\,\fst{4.52} & 0.50\,/\,0.50 \\
    LanPaint~\cite{zheng2025lanpaint} & 0.266 & 0.006 & \snd{0.707} & \snd{0.657} & \fst{0.239} & \snd{0.69} & 1.68 & \snd{4.34} & 0.50 & 2.02\,/\,1.15 & \snd{4.73}\,/\,\fst{4.52} & 0.50\,/\,0.51 \\
    \multicolumn{6}{l}{\textit{Multi-camera video}} & & & & & & & \\
    SynCamMaster$^\dagger$~\cite{bai2024syncammaster} & 0.152 & 0.005 & \trd{0.670} & 0.575 & 0.229 & 0.56 & 1.60 & 3.19 & 0.26 & 2.02\,/\,1.58 & 3.05\,/\,2.37 & 0.26\,/\,0.25 \\
    \midrule
    \ours{} (ours) & 0.824 & 0.391 & 0.644 & \trd{0.586} & \trd{0.231} & \fst{0.80} & \snd{3.88} & \trd{4.21} & \fst{0.92} & \snd{3.52}\,/\,\trd{3.87} & \trd{4.12}\,/\,\trd{4.20} & \fst{0.88}\,/\,\fst{0.82} \\
    \bottomrule
  \end{tabular}}
\end{table*}

\begin{figure*}[t]
  \centering
  \includegraphics[width=\textwidth]{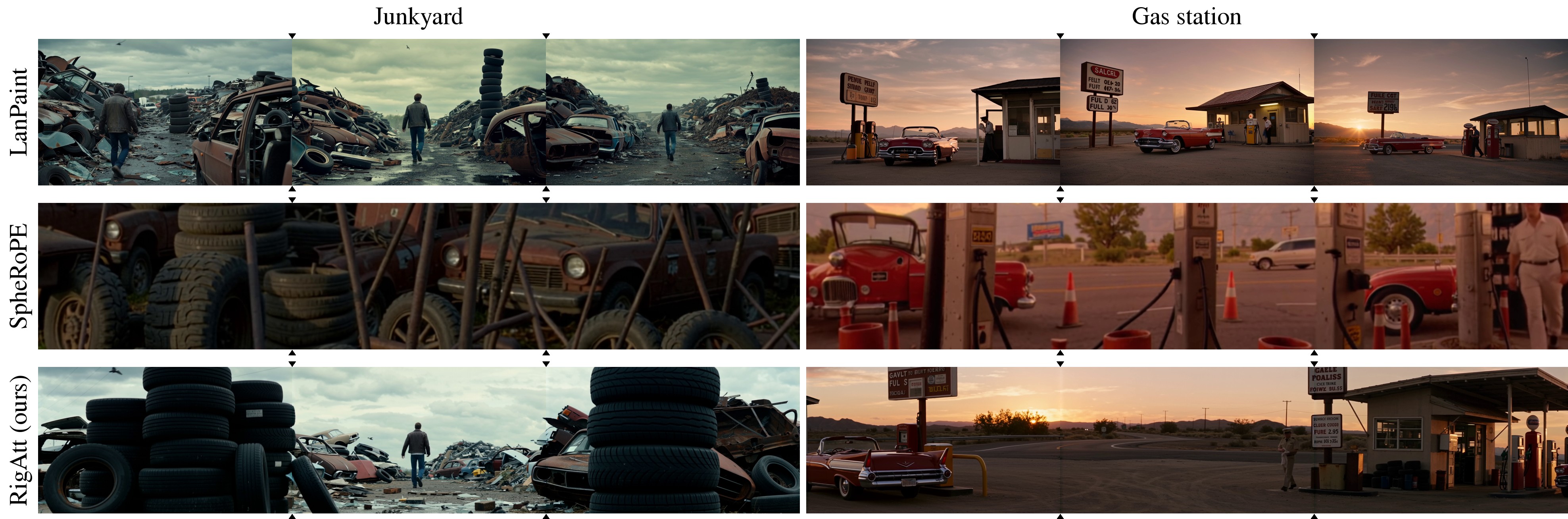}
  \caption{\textbf{Cameras that share no pixels.} The front $180^\circ$ of the no-overlap rig (FRONT LEFT, FRONT, FRONT RIGHT, side by side) at 1.5\,s, for two VBench prompts; triangles mark the seams. Overlap-editing methods keep the quality of independent views but do not join them; panorama canvases join them at low per-view quality. \ours{} generates one detailed scene across the seams.}
  \label{fig:nooverlap}
\end{figure*}

\chg{Unless noted otherwise, our} video results use a frozen Wan2.2-A14B~\cite{wan2025wan}, with rig attention in every block of both the high-noise and the low-noise expert, and each camera reading its two ring neighbours.
We keep the public sampler and generate 49 frames per camera at $832{\times}480$ and 16\,fps.

\subsection{\texorpdfstring{\chg{Cameras That Share No Pixels}}{Cameras That Share No Pixels}}
\label{sec:nooverlap}

\begin{figure}[t]
  \centering
  \includegraphics[width=\linewidth]{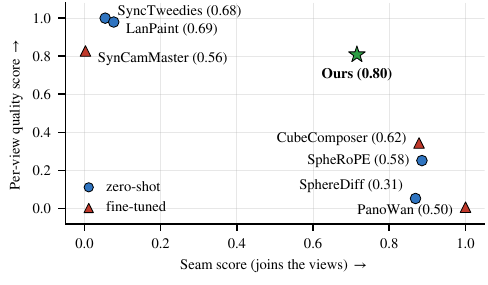}
  \caption{\textbf{Joining the views against per-view quality} on the no-overlap rig. Each axis is a normalized group score of \cref{tab:nooverlap}; the overall score is in parentheses.}
  \label{fig:tradeoff}
\end{figure}

\paragraph{Setup.}
The \emph{no-overlap rig} has six co-centred $60^\circ$ pinholes turned $60^\circ$ apart, so that neighbouring views share no pixels and together tile a $360^\circ$ panorama.
We use 60 scene prompts from VBench~\cite{huang2024vbench}, with the same seeds for every method.
We compare against panorama and overlap-editing methods, and against a multi-camera video model.
Panorama methods paint one $360^\circ$ canvas and cut it into the six views: SpheRoPE~\cite{hirschorn2026spherope} and SphereDiff~\cite{park2025spherediff} without training, and PanoWan~\cite{xia2025panowan} and CubeComposer~\cite{li2026cubecomposer} fine-tuned.
Overlap-editing methods SyncTweedies~\cite{kim2024synctweedies} and LanPaint~\cite{zheng2025lanpaint} couple independent cameras through their shared pixels, which is expected to fail in this no-overlap setting. We evaluate them on a rig with overlap in \supp{sec:suppl-overlap}.
SynCamMaster~\cite{bai2024syncammaster} is fine-tuned on synchronized views.
The training-free baselines run on our backbone, the fine-tuned ones on their native backbone with the checkpoints provided by the authors.
Seam correlation and gradient correlation compare the brightness profiles on the two sides of each seam and their derivatives, which follow edges across it.
Per-view quality is MUSIQ~\cite{ke2021musiq} and CLIP-IQA+~\cite{wang2023clipiqa} on each full view, and text alignment uses the CLIP score~\cite{radford2021clip}.
Since no single metric captures both a joined rig and good views, the overall score min-max normalizes each metric over the compared methods (1 = best), averages within each group (seams, per-view quality, text), and averages the three groups; the user-study Overall does the same over the two ratings (\supp{sec:suppl-metrics}).
In a user study, 20 raters scored the clips of the same 60 prompts, about 10 prompts each, from 1 to 5 for per-view quality and for cross-view consistency; for comparison, two AI raters, Claude Opus 5.5 and GPT-6.1, scored all 60 blind, with the same questions (protocol in \supp{sec:suppl-user-study}).

\paragraph{Results.}
The scores are presented in \cref{tab:nooverlap} and illustrated in \cref{fig:nooverlap} for one panorama and one overlap-editing baseline.
Each baseline family is built for one side of the trade-off, and leads its own columns; but none is strong on both.
Without shared pixels, overlap editing has nothing to act on and collapses to independent cameras: SyncTweedies and LanPaint score as the stock model (seam correlation 0.237 and 0.266 against 0.264, MUSIQ 0.718 and 0.707 against 0.702), and SynCamMaster joins the views even less (0.152).
The panorama canvases join the views (0.82 to 0.93), since both sides of each seam are cut from one image, but a $60^\circ$ view is then a small crop of that canvas, and its MUSIQ falls to 0.32--0.48.
\ours{} is the only method that joins the views (0.824) while staying close to the per-view quality of the unmodified backbone (MUSIQ 0.644, against 0.702 for stock), and it has the best overall score (0.80, against 0.69), visualized in \cref{fig:tradeoff}.
\dnew{The ranking does not hinge on equal weights: doubling the weight of any one group, or dropping the text group, leaves \ours{} first (\supp{sec:suppl-metrics}).}
The canvases remain ahead at the seam itself, with gradient correlation 0.55--0.69 against 0.391.
In the user study, \ours{} has the best overall rating (0.92, against 0.72 for SpheRoPE) and is the only method rated above 3.8 on both questions. \chg{Its} views are rated close to those of the overlap-editing methods (4.21 against 4.34--4.42), which, with SynCamMaster, are rated lowest on consistency (1.60--1.68), and its consistency (3.88) is second only to SpheRoPE (4.07), whose views are rated far lower (3.01).
Both AI raters also rate \ours{} best overall; they rank per-view quality almost as the human raters do, but disagree on consistency, where both place PanoWan first.

\paragraph{Rigs with overlap.}
Where neighbouring cameras share a strip, the overlap editors make it agree by construction, yet this is not one scene (\supp{sec:suppl-overlap}).
Past the strip, each view remains an independent sample of the prompt, with its own alley or fountain and its own lighting: neighbouring interiors are as alike as independent cameras' (DINOv2 ring similarity within 0.04 of stock's 0.78), \chg{while those of \ours{} drop to 0.64, toward the 0.48--0.62 of panoramas, which are one scene by construction}.
The overlap's boundary becomes a new seam inside each view, and averaging blurs the strip.
A blind AI rater judges \ours{} more like one scene on 87--93\% of the prompts.

\subsection{\texorpdfstring{\chg{Automotive Multi-View Generators}}{Automotive Multi-View Generators}}
\label{sec:nuscenes}

\begin{figure*}[t]
  \centering
  \scriptsize
  \setlength{\tabcolsep}{0pt}
  \includegraphics[width=\textwidth]{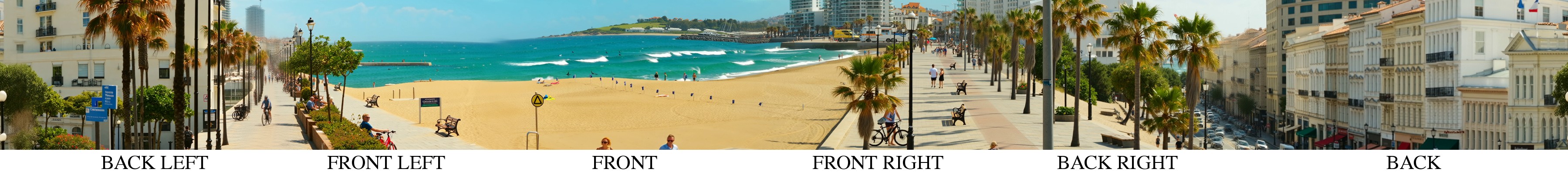}\\[1pt]
  (a) A prompt per camera, stitched $360^\circ$: city street at the back, promenade at the sides, beach at the front. Frame 24 of 49.\\[4pt]
  \begin{minipage}[b]{0.745\textwidth}
    \newlength{\qw}\setlength{\qw}{0.95\linewidth}
    \newcommand{\row}[2]{\rotatebox{90}{\makebox[0.124\qw]{#1}}\hfill\includegraphics[width=\qw]{fig/qual/#2.jpg}\\[2pt]}
    \hfill\makebox[0.112\qw]{\textsc{FRONT}}\makebox[0.444\qw]{\textsc{LEFT} + \textsc{FRONT} stitched, earlier frame}\makebox[0.444\qw]{later frame}\\[1pt]
    \row{(b) skeleton}{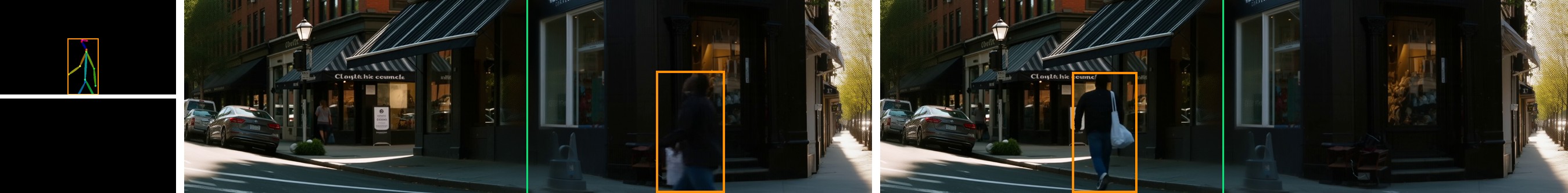}
    \row{(c) skeleton}{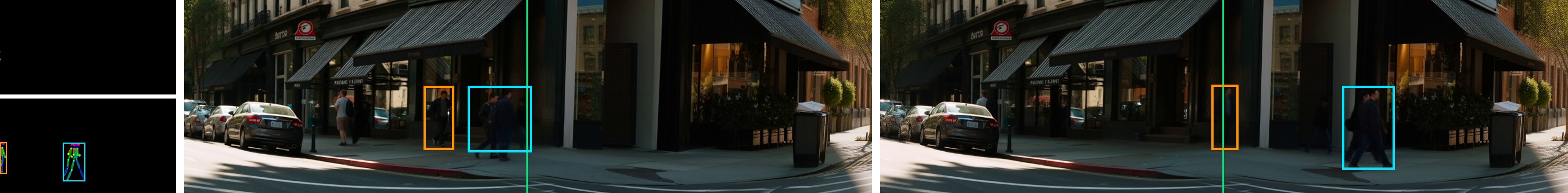}
    \row{(d) depth}{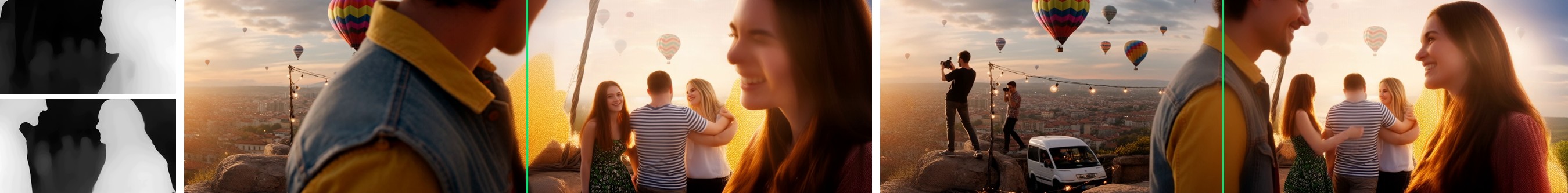}
  \end{minipage}\hfill
  \begin{minipage}[b]{0.235\textwidth}
    \centering
    \includegraphics[width=\linewidth]{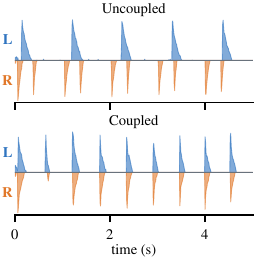}\\[2pt]
    (e) Two audio streams
  \end{minipage}
  \caption{\textbf{Per-view control and audio}\chg{.} (a) Six cameras, each with its own prompt. 
  (b--d) VACE control on \textsc{FRONT} only (Wan2.2-VACE-Fun-A14B); \textsc{LEFT} has no condition, and does not use VACE. 
  The first column is \textsc{FRONT}'s condition at the two frames (earlier above); the green line is the seam between \textsc{LEFT} and \textsc{FRONT}, and boxes mark each pedestrian and its skeleton. 
  In (b) the walker leaves \textsc{FRONT} and continues in \textsc{LEFT} unconditionally, with \chg{its} identity and \chg{behaviour} maintained.
  In (c) the orange walker is already in \textsc{LEFT} at the earlier \chg{frame}. The unconditioned view, \chg{which reads \textsc{FRONT}'s later frames}, renders the person in advance so \chg{its} later conditioned appearance in the \textsc{FRONT} view is consistent.
  (d) demonstrates dense depth conditioning on the \textsc{FRONT} view.
  \chg{(e) LTX-2.3 audio, prompt `snare': loudness of the left (L, blue, above) and right (R, orange, below) streams.} Uncoupled, the two play their hits at different times. \chg{Coupled, the two streams play their hits together.}}
  \label{fig:qual}
\end{figure*}

\begin{table}[t]
  \centering
  \caption{\textbf{Comparison against automotive specialists}, 50 clips of 49 frames, nuScenes rig. Every method gets the first frame of each camera; Box, Map, and Ego mark the further inputs: future 3D boxes, map, and ego motion. While \ours{} is applied zero-shot, all baselines are trained on nuScenes \chg{multi-view} scenes. \textit{Stock} (our backbone, independent cameras) bounds per-camera fidelity from above and is not a rig method, so it is not ranked. \fst{Best}, \snd{second}, \trd{third}.}
  \label{tab:nuscenes}
  \footnotesize
  \setlength{\tabcolsep}{1.8pt}
  \setlength{\aboverulesep}{0pt}\setlength{\belowrulesep}{0pt}\renewcommand{\arraystretch}{1.15}
  \resizebox{\columnwidth}{!}{%
  \begin{tabular}{l|ccc|cccccc}
    \toprule
    Method & Box & Map & Ego & FID$\downarrow$ & FVD$\downarrow$ & KID$\downarrow$ & MEt3R$\downarrow$ & KPM$_4\uparrow$ & KPM$_8\uparrow$ \\
    \midrule
    MagicDrive-V2~\cite{gao2025magicdrive} & \checkmark & \checkmark & \checkmark & \snd{36.2} & 294 & 0.017 & \snd{0.398} & \snd{0.603} & \snd{0.056} \\
    DiST-4D~\cite{guo2025dist} & \checkmark & \checkmark & \checkmark & 38.7 & \snd{231} & \fst{0.011} & \snd{0.398} & \trd{0.582} & \trd{0.054} \\
    DreamForge~\cite{mei2024dreamforge} & \checkmark & \checkmark & \checkmark & \fst{33.6} & 328 & \trd{0.014} & 0.437 & 0.486 & 0.024 \\
    DriveDreamer-2~\cite{zhao2025drivedreamer} & \checkmark & \checkmark & -- & 41.9 & 297 & 0.015 & 0.426 & 0.502 & 0.045 \\
    OpenDWM~\cite{opendwm}, layouts & \checkmark & \checkmark & \checkmark & 49.9 & \fst{213} & 0.029 & 0.441 & 0.470 & 0.026 \\
    \midrule
    OpenDWM, no layout & -- & -- & -- & 74.4 & \trd{265} & 0.050 & 0.488 & 0.249 & 0.014 \\
    \textit{Stock} & -- & -- & -- & \textit{31.7} & \textit{211} & \textit{0.007} & \textit{0.552} & \textit{0.162} & \textit{0.015} \\
    \ours{} (ours) & -- & -- & -- & \trd{38.4} & 272 & \fst{0.011} & \fst{0.306} & \fst{0.638} & \fst{0.072} \\
    \bottomrule
  \end{tabular}}
\end{table}

\chg{We compare against automotive multi-view video generators on} the nuScenes~\cite{caesar2020nuscenes} \emph{overlap rig}\chg{, six calibrated cameras whose neighbours overlap}.
\chg{Here the backbone is Wan2.2-I2V-A14B with rig attention}, where each camera gets its first frame, the calibration, and one caption per clip.
We score 50 validation clips with FID~\cite{heusel2017fid}, FVD~\cite{unterthiner2018fvd}, and KID~\cite{binkowski2018kid} for frame and video quality, and across views with MEt3R~\cite{asim2025met3r} and keypoint matching (KPM)~\cite{wang2024driving}.
\chg{Without training, \ours{} has the lowest cross-view error of all methods (MEt3R 0.306, against 0.398--0.488 for the trained generators) and the most cross-view matches.}
\chg{Applied zero-shot, its fidelity is competitive: it ties for the lowest KID, its FID of 38.4 lies within the range of the specialists given layouts (33.6--49.9), all of which also take future boxes and maps, most of them ego motion, and its FVD of 272 is mid-range.}
\chg{Stock is the same backbone, sampler, and inputs without rig attention, and it has the highest cross-view error of all (MEt3R 0.552) and among the fewest matches (KPM$_4$ 0.162); adding rig attention alone takes it to the lowest error (0.306) and the most matches (0.638), so the cross-view gains come from rig attention, not from the setup, at a moderate fidelity cost (FID 38.4 against 31.7).}

\subsection{Ablation}
\label{sec:ablations}

\begin{table}[t]
  \centering
  \caption{\textbf{From independent cameras to placement}, overlap rig, 60 VBench prompts. Each row adds one step to the previous one. MUSIQ is per view. Best in bold.}
  \label{tab:ablation}
  \small
  \setlength{\tabcolsep}{4pt}
  \resizebox{\columnwidth}{!}{%
  \begin{tabular}{l ccc}
    \toprule
    & MEt3R$\downarrow$ & TSED$\uparrow$ & MUSIQ$\uparrow$ \\
    \midrule
    Stock (independent) & 0.588 & 0.000 & \textbf{0.702} \\
    + \chg{shared attention} & 0.567 & 0.000 & 0.497 \\
    + one shift & 0.292 & 0.483 & 0.631 \\
    + per-token (ours) & \textbf{0.254} & \textbf{0.745} & 0.627 \\
    \bottomrule
  \end{tabular}}
\end{table}

\Cref{tab:ablation} builds rig attention up from independent cameras.
\chg{\emph{Shared attention} lets each camera read its two neighbours' keys and values at their own, native positions, as in earlier work~\cite{huang2025dreamcube,tewel2024consistory} on backbones whose attention has no positional encoding~\cite{rombach2022high,podell2024sdxl}.}
\emph{One shift per neighbour} moves each neighbour's whole grid by one rigid offset, the median of $\pi_r(\mathbf{d}_{n,j}) - \mathbf{u}_{n,j}$ over its tokens in $\mathcal{I}_n$.
\emph{Per-token placement} is \cref{eq:placement}: tokens the reader sees go to their projected positions, and the rest continue the grid past the edge.
\chg{Shared attention} does not couple the rig: MEt3R and TSED~\cite{yu2023long} stay at the level of independent cameras, and per-view quality drops (MUSIQ 0.497 against 0.702).
It is not independent either. Its views share many more SIFT~\cite{lowe2004distinctive} matches than stock (a median of 213 per camera pair and frame, against 16), yet none fits the rig's epipolar geometry, and the interiors of neighbouring cameras, where they share no rays, reach a DINOv2 cosine similarity of 0.96 (stock 0.78): the model copies one view into its neighbours (\supp{sec:suppl-plain-join}).
\chg{The cause is RoPE: every camera uses the same coordinates, so a neighbour's token at row $i$ and column $j$ is rotated like the reader's own token there, and identical views become a fixed point of the joint update, since reading a copy of oneself at one's own positions duplicates every key and value and leaves the attention output unchanged.}
One shift per neighbour couples the views (TSED 0.483) and keeps their interiors distinct (\chg{DINOv2 interior similarity 0.64, against 0.78 for stock}), but a single rigid offset aligns appearance more than geometry.
Per-token placement raises agreement further (TSED 0.745, MEt3R 0.254) at the same per-view quality as one shift (MUSIQ 0.627 against 0.631).

\subsection{\texorpdfstring{\chg{Per-View Control and Irregular Rigs}}{Per-View Control and Irregular Rigs}}
\label{sec:control}

Since text cross-attention is untouched, each camera can follow its own prompt, and since each camera keeps its own model copy, it can also take its own spatial condition\chg{; \cref{fig:qual}a--d shows both on the overlap rig}.
With a prompt per camera, the contents meet at the seams: the beach turns into a promenade and then a city street.
With VACE~\cite{jiang2025vace} control (Wan2.2-VACE-Fun-A14B) on a single camera, given as a skeleton or a depth map, the controlled camera follows its condition, and its neighbours, which have none, continue the same scene; a person leaving the controlled view walks on in the next one with the same identity and gait (\cref{fig:qual}b).
The neighbours also prepare for the condition. In \cref{fig:qual}c, a skeleton enters \textsc{FRONT} only at 1.8\,s, yet the unconditioned \textsc{LEFT} shows that person from the first frame, walking towards \textsc{FRONT}, so the two views agree when the skeleton arrives: \chg{\textsc{LEFT} reads \textsc{FRONT}'s} tokens at every latent time, including later ones.
\chg{Rig attention also handles rigs that do not tile a panorama: an irregular rig whose cameras are turned and pitched differently (\supp{sec:suppl-nonuniform}), and a narrow rig whose cameras are separated by wedges that no camera sees (\supp{sec:suppl-narrow}), where a figure that leaves one camera reappears in the next a few frames later.}

\subsection{\texorpdfstring{\chg{Beyond Video}}{Beyond Video}}
\label{sec:beyond}

On the audio branch of LTX-2.3~\cite{hacohen2026ltx}, two streams of one prompt, generated from independent noise, read each other with placement the identity on the time axis.
Coupled, they play the same events at the same times (\cref{fig:qual}e); \chg{the correlation of their loudness envelopes rises from 0.291 to 0.742, higher in all ten prompt and seed pairs.}
On the text-to-image backbone FLUX.1-dev~\cite{flux2024}, six independent images of a prompt become one $360^\circ$ scene (\supp{sec:suppl-flux}).
\section{Conclusion}
\label{sec:limitations}
We show that a frozen single-view video model can generate one continuous scene across a multi-camera rig without training, with each view keeping its own prompt or condition.
Rig Attention places each neighbour's keys, from the calibration alone, where the reader would see them and beyond its field of view, repairing shared attention, whose views copy one another under RoPE.
On a rig whose cameras share no pixels, it alone joins the views at near-backbone per-view quality; on nuScenes it has the lowest cross-view error of all tested generators; and it carries over to image and audio backbones.

\textbf{Limitations.} The placement assumes that \chg{the cameras} share one optical centre, so \chg{tokens are} placed by rotation only.
When the cameras are apart, a token's place also depends on its depth, which our setup does not estimate.
\chg{Small offsets are tolerated (nuScenes)}; wide-baseline rigs are future work.

\section*{LLM Usage Statement}
\label{sec:llm}

A large language model was used to draft and edit the prose of this paper from the authors' notes, measured scores, and implementation.
It did not generate the videos, choose the reported numbers, or stand in for the experimental record.
Separately, two AI models, Claude Opus 5.5 and GPT-6.1, served as additional raters in the user study, reported alongside the human raters (\cref{tab:nooverlap}).
The authors are responsible for the claims, the scores, and the citations.

{
    \small
    \bibliographystyle{ieeenat_fullname}
    \bibliography{main}
}

\clearpage
\setcounter{page}{1}
\twocolumn[
  \centering
  \Large
  \textbf{\thetitle}\\
  \vspace{0.5em}Supplementary Material \\
  \vspace{1.0em}
]

\appendix
\renewcommand{\dblfloatpagefraction}{0.5}
This supplement extends the evaluation of the main paper.
\Cref{sec:suppl-baselines} details the baselines, the placement, and the cost of rig attention, and \cref{sec:suppl-overlap} compares it with the overlap-editing methods on a rig whose cameras overlap.
\Cref{sec:suppl-nonuniform,sec:suppl-narrow} go beyond the rings of the main paper, to irregular rigs and to a rig whose cameras share no edge, and \cref{sec:suppl-plain-join} shows what shared attention does without placement.
\Cref{sec:suppl-beyond} shows that rig attention is not tied to one model: it runs unchanged on two more video backbones, LTX-2.3 and LongCat-Video, on the image model FLUX.1-dev, and on audio.
\Cref{sec:suppl-metrics,sec:suppl-user-study} give the metrics and the user study.

\section{Baselines}
\label{sec:suppl-baselines}

Throughout, \emph{stock} is our frozen backbone with the same sampler, prompts, seeds, and inputs, each camera generated on its own, without rig attention.
The training-free baselines, SpheRoPE~\cite{hirschorn2026spherope}, SphereDiff~\cite{park2025spherediff}, SyncTweedies~\cite{kim2024synctweedies}, and LanPaint~\cite{zheng2025lanpaint}, are adapted to and run on the same frozen Wan2.2-T2V-A14B as ours, with the same prompts and seeds.
The fine-tuned baselines run on the backbones they were trained on: PanoWan~\cite{xia2025panowan} and SynCamMaster~\cite{bai2024syncammaster} on Wan2.1-T2V-1.3B, and CubeComposer~\cite{li2026cubecomposer} on Wan2.2-TI2V-5B.

\paragraph{Canvas size.}
SpheRoPE paints a 2048$\times$1024 canvas on the same Wan2.2-T2V-A14B, 8,192 tokens per latent frame, close to the 9,360 of our six 480$\times$832 views, so the two spend about the same tokens.
The canvas spreads them over the whole sphere, poles included, so at the centre of each view it has about 2.2$\times$ fewer pixels per degree than our views, and its crops are upsampled to the rig's resolution.
A canvas whose crops matched our views would be about 4530$\times$2260 pixels, about 40,000 tokens per latent frame in one attention sequence: 11$\times$ the largest resolution Wan2.2 supports (720p) and 4$\times$ the tokens of our six views.
SpheRoPE's authors note that their method inherits the backbone's resolution ceiling~\cite{hirschorn2026spherope}.
With a fixed backbone, a canvas therefore trades per-view resolution for the whole sphere, while rig attention spends its tokens on the views alone.

\paragraph{nuScenes.}
The nuScenes baselines of \mainref{tab:nuscenes} are the released models, trained on nuScenes.
\Cref{tab:suppl-av-inputs} lists their inputs.
The 50 clips are drawn at random from the nuScenes validation split, and every method generates the same clips from the same first frames.
Clips run at 12\,Hz, the rate of nuScenes' annotations, so the 49 frames span about 4\,s.
FID, KID, and FVD use all 150 validation scenes as the reference; MEt3R and KPM compare the neighbouring cameras of each generated set.
On nuScenes, \ours{} runs on Wan2.2-I2V-A14B and takes each camera's first frame, as every baseline does.
The first frames set the appearance of nuScenes, and they agree across the cameras at frame 0.
Stock, given the same frames, drifts apart over the clip (MEt3R 0.552), while rig attention keeps the cameras consistent (0.306).

\paragraph{Cost.}
Timed at 50 steps on the six-camera ring (480$\times$832, 49 frames), each camera runs on its own H100 and, at every self-attention layer, gathers the keys and values of its two neighbours from their GPUs; one video takes 555\,s and 38.3\,GB of peak allocated GPU memory per camera, against 258\,s and 32.9\,GB for stock on the same six GPUs.
At the 40 steps of our results, one video takes 420\,s and 38.4\,GB per camera.

\paragraph{Placement in detail.}
A camera with intrinsics $K$ and camera-to-world rotation $R$ sees the ray $\mathbf{d} \propto R K^{-1}(x, y, 1)^\top$ at pixel $(x, y)$.
With the VAE stride of 8 and the patch of 2, a token covers 16$\times$16 pixels, and its ray $\mathbf{d}_{n,j}$ in \mainref{eq:placement} is the ray through the centre of its patch, at $x = 16(c + \tfrac12)$, $y = 16(r + \tfrac12)$ for row $r$ and column $c$.
The projection into the reader's grid inverts this: with $(u, v, 1)^\top \propto K_r R_r^\top \mathbf{d}$, $\pi_r(\mathbf{d}) = (v/16 - \tfrac12,\, u/16 - \tfrac12)$, so each of the reader's own tokens falls on its own integer row and column.
Each reader thus places its neighbours on its own image plane; there is no shared panorama or spherical coordinate.
Only rays within $75^\circ$ of the reader's optical axis are projected.
$\mathcal{I}_n$ holds the tokens that land within two tokens of the reader's grid; a neighbour with fewer than 8 such tokens is treated as sharing no pixels, and its single shift is the median of $\pi_r(\mathbf{d}_{n,j}) - \mathbf{u}_{n,j}$ over the tokens that land nearest outside the reader's columns, within one token of the nearest.
The positions depend on the calibration alone, so they are the same at every frame, layer, and denoising step.

\begin{table}[!h]
  \centering
  \caption{Inputs of the nuScenes methods of \mainref{tab:nuscenes}. Every method gets the first frame of each camera.}
  \label{tab:suppl-av-inputs}
  \footnotesize
  \setlength{\tabcolsep}{3pt}
  \resizebox{\columnwidth}{!}{%
  \begin{tabular}{l cccc}
    \toprule
    Method & Future 3D boxes & Future map & Future ego motion & Trained on nuScenes \\
    \midrule
    OpenDWM~\cite{opendwm}, no layout & $\times$ & $\times$ & $\times$ & \checkmark{} (and other datasets) \\
    MagicDrive-V2~\cite{gao2025magicdrive} & \checkmark{} (real, every frame) & \checkmark & \checkmark & \checkmark \\
    DiST-4D~\cite{guo2025dist} & \checkmark & \checkmark & \checkmark & \checkmark \\
    DreamForge~\cite{mei2024dreamforge} & \checkmark & \checkmark & \checkmark & \checkmark \\
    DriveDreamer-2~\cite{zhao2025drivedreamer} & \checkmark & \checkmark & $\times$ & \checkmark \\
    OpenDWM, layouts & \checkmark & \checkmark & \checkmark{} (recorded path) & \checkmark \\
    \midrule
    \ours{} (ours) & $\times$ & $\times$ & $\times$ & $\times$ (training-free) \\
    \bottomrule
  \end{tabular}}
\end{table}

\begin{figure*}[tp]
  \centering
  \setlength{\tabcolsep}{2pt}
  \begin{tabular}{cc}
    \includegraphics[width=0.49\textwidth]{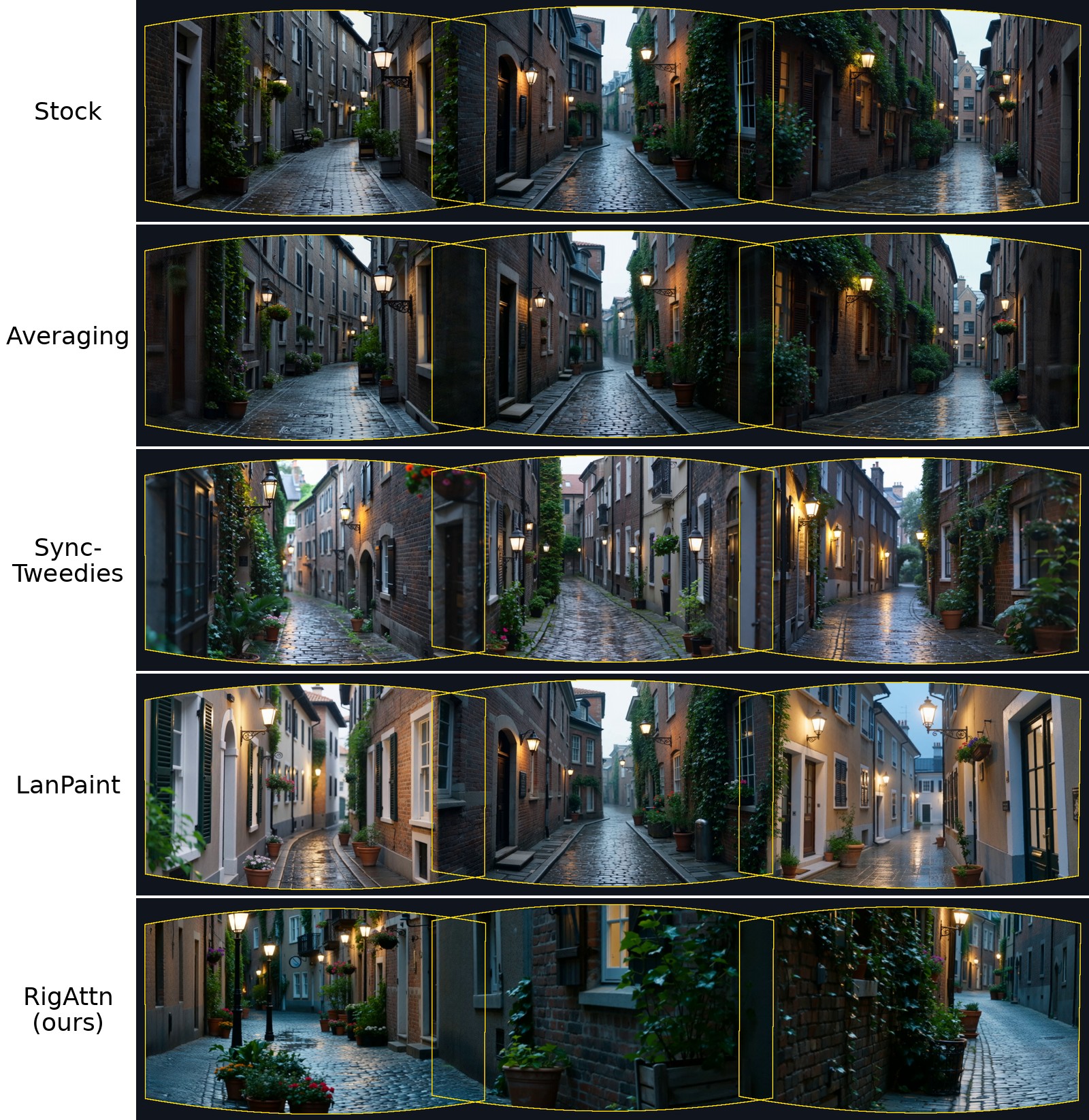} &
    \includegraphics[width=0.49\textwidth]{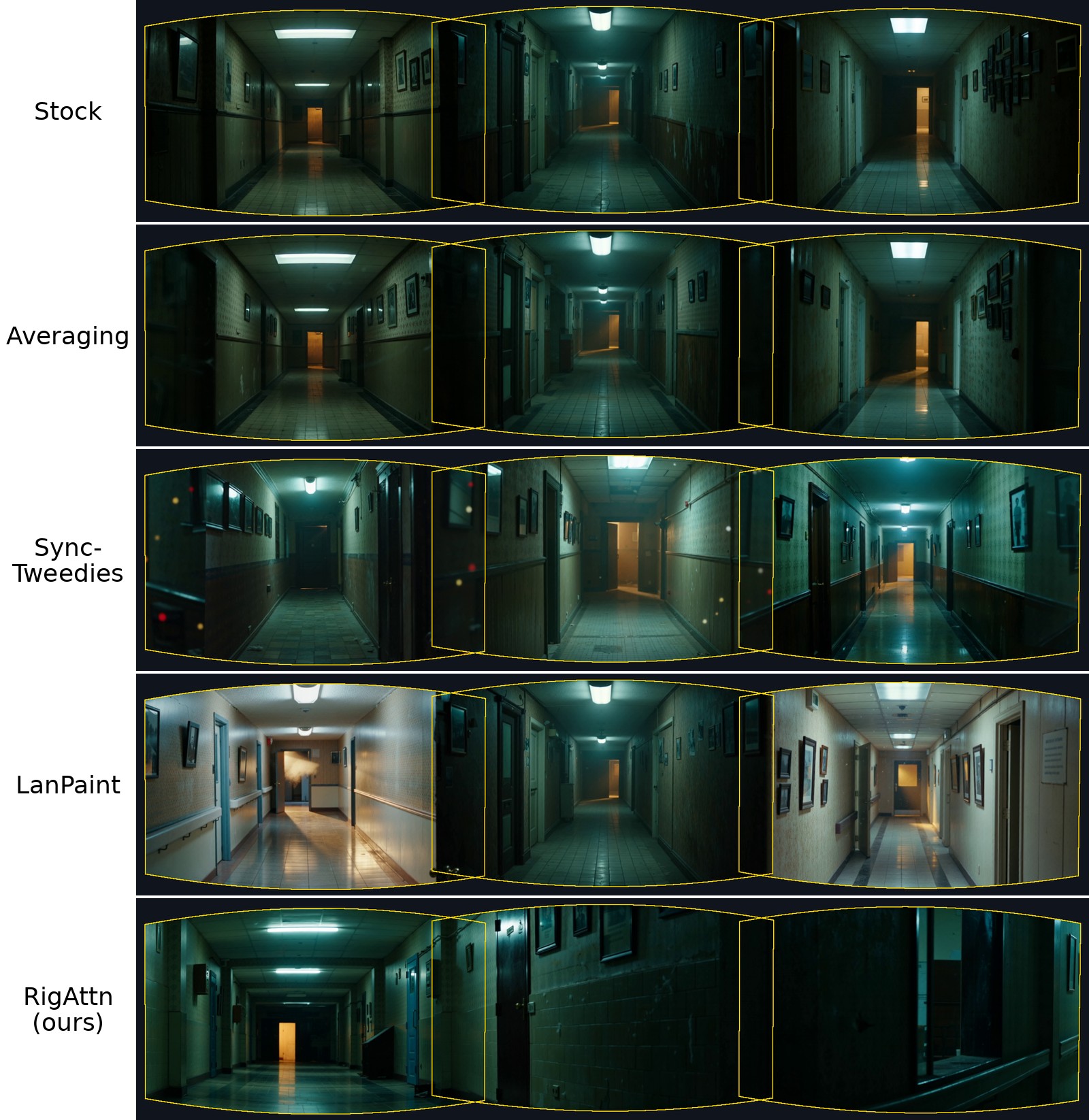} \\
    \small Alley & \small Corridor \\[3pt]
    \includegraphics[width=0.49\textwidth]{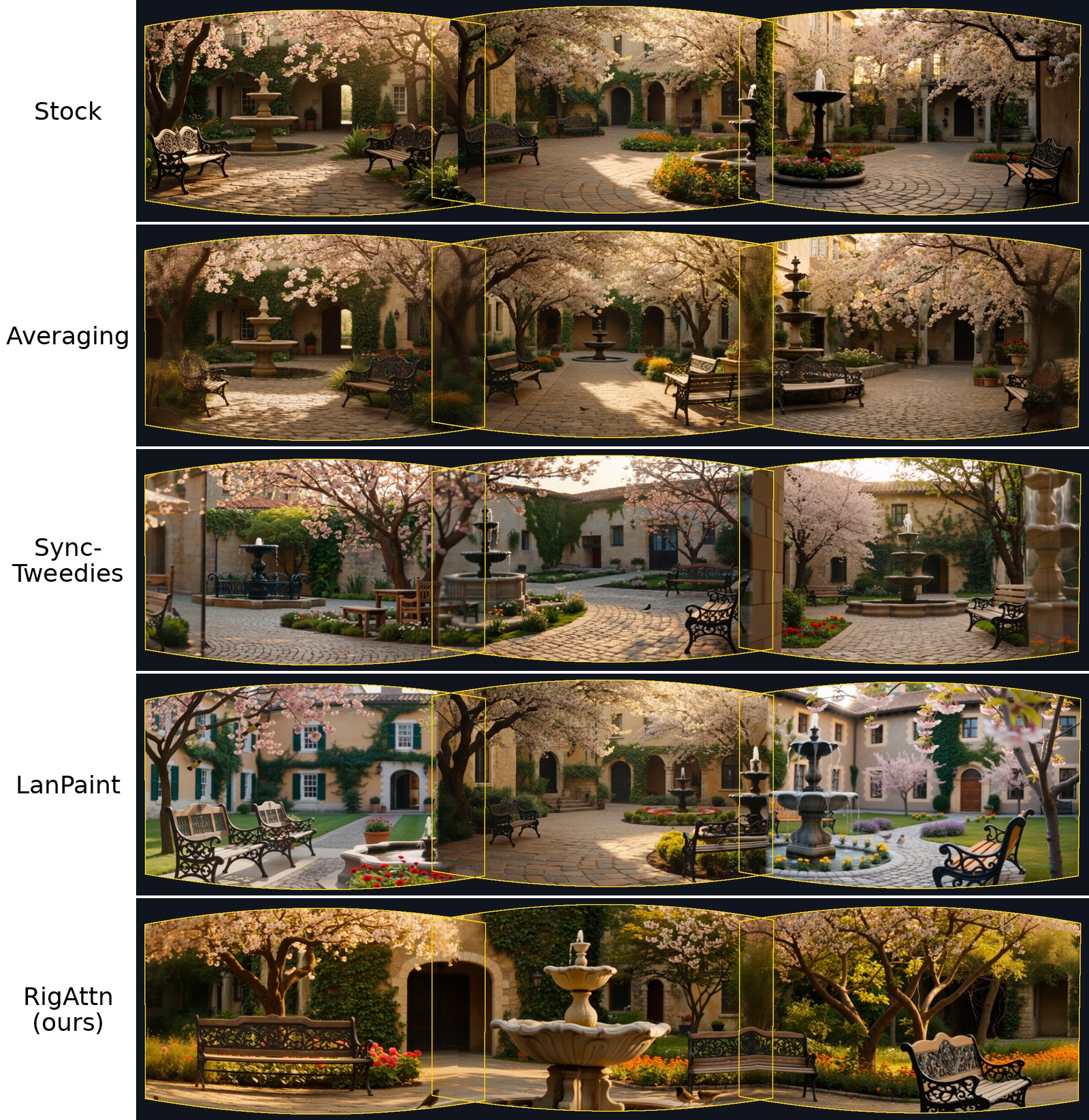} &
    \includegraphics[width=0.49\textwidth]{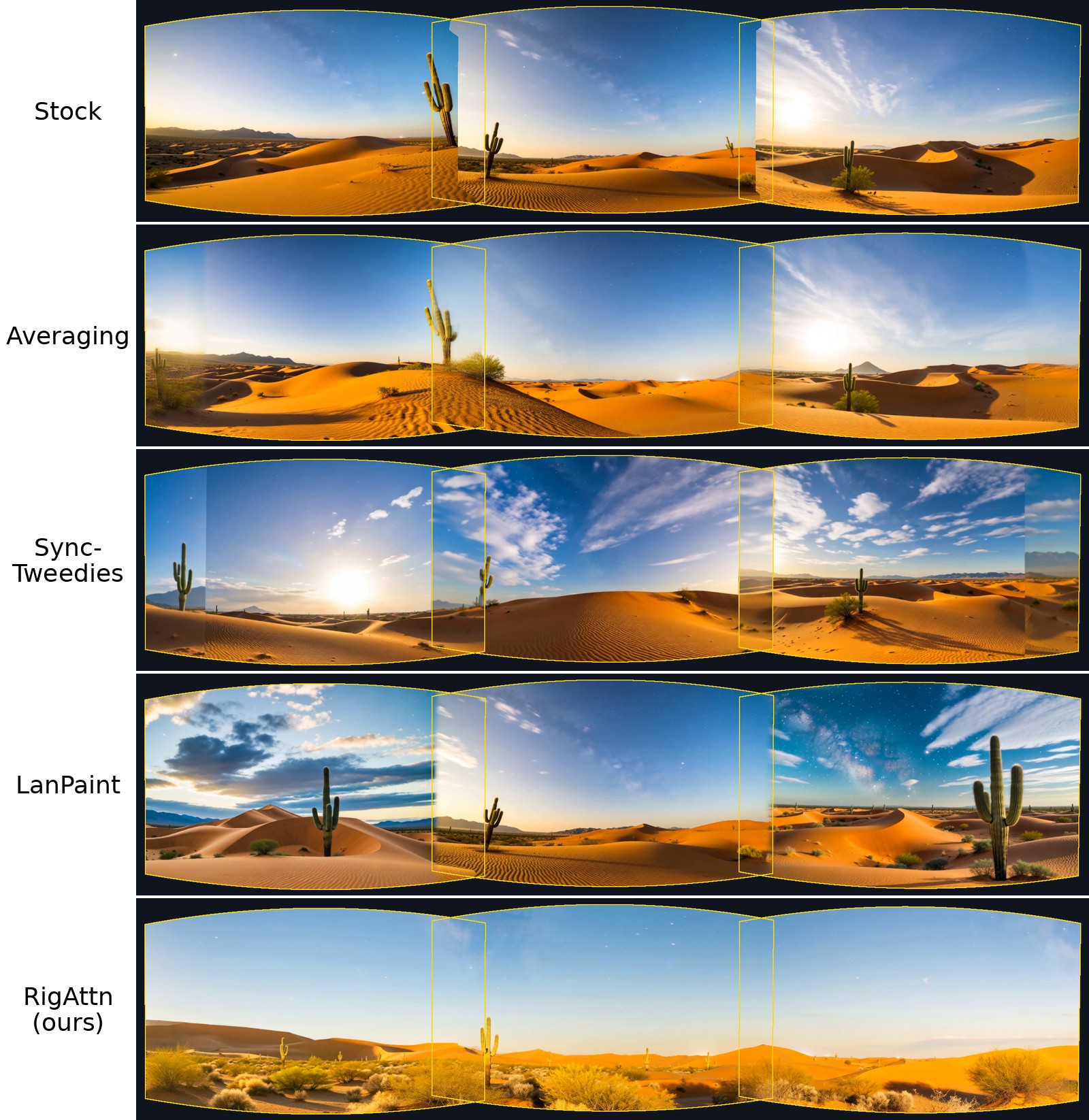} \\
    \small Courtyard & \small Desert \\
  \end{tabular}
  \caption{\textbf{Overlap agreement is not one scene.} First frame of the three front cameras (front left, front, front right), stitched by their rotations into one panorama; each camera is outlined, and the overlaps lie where the outlines cross. The overlap editors agree inside the overlaps and show a separate version of the prompt in each camera: an alley, a corridor, or a fountain facing every camera, a corridor lit differently in each camera and a starry sky beside a daytime one (LanPaint). In ours the three cameras show one place. More video demos on the project page.}
  \label{fig:suppl-overlap}
\end{figure*}

\begin{figure*}[t]
  \centering
  \includegraphics[width=\textwidth]{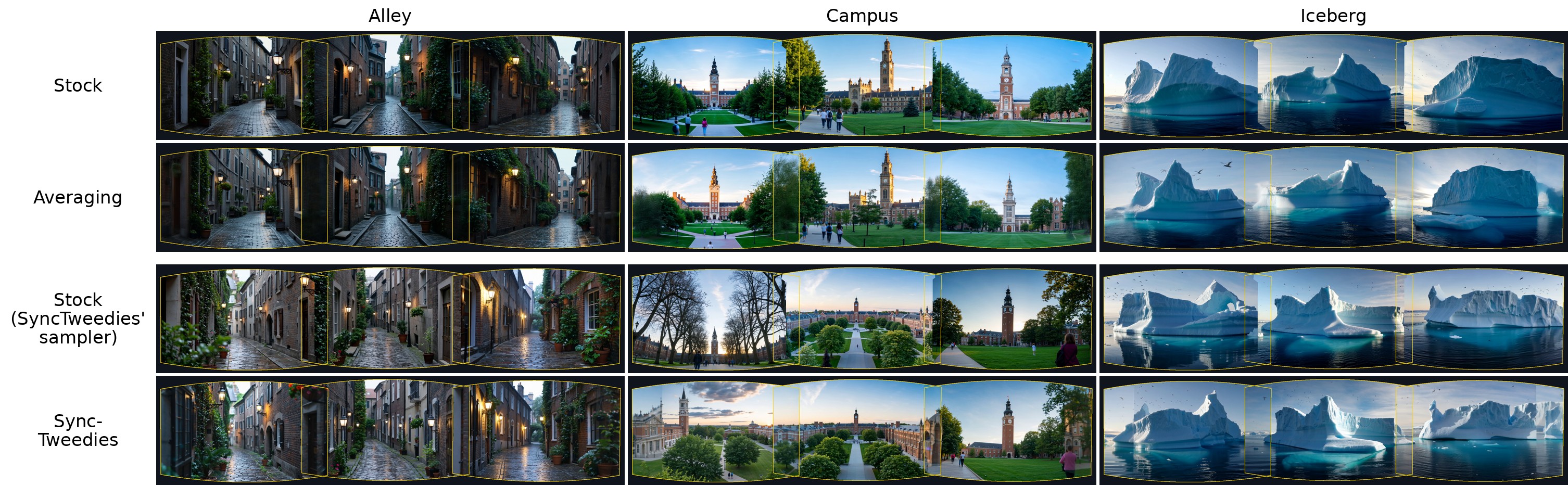}
  \caption{\textbf{Each overlap editor keeps its own stock sample.} First frame of the three front cameras, stitched as in \cref{fig:suppl-overlap}. Averaging shares our sampler and seeds, so its stock is ours; SyncTweedies' stock is its own pipeline with the synchronization switched off. Beyond the overlaps, averaging repeats its stock sample; SyncTweedies keeps most of its stock's layout and departs from it more than averaging (the left camera of the campus). Ours, a different image from stock, is in \cref{fig:suppl-overlap}.}
  \label{fig:suppl-keeps-stock}
\end{figure*}

\section{Overlap-editing methods on a rig with overlap}
\label{sec:suppl-overlap}

Overlap-editing methods align the overlap strip by construction.
We show that agreement in the overlap does not make one coherent scene.

\paragraph{Setup.}
The \emph{overlap rig} has six cameras with the nuScenes calibration, whose neighbours share a strip; we use the 60 VBench prompts and seeds of \mainref{sec:nooverlap}.
We compare three overlap editors.
\emph{SyncTweedies}~\cite{kim2024synctweedies} is ported to Wan as its authors define it, with its own sampler and seeds.
\emph{Averaging} is the same rule inside our sampler and seeds: at every step, each latent position seen by several cameras is replaced by the mean of their clean estimates; it differs from stock and from ours only in the coupling.
\emph{LanPaint}~\cite{zheng2025lanpaint} keeps one camera and inpaints the others from the overlap they share with their neighbours.
Their overlap-agreement scores (TSED, MEt3R) are high by construction, so we do not use them here.

\subsection{Overlap agreement is not one scene}
\label{sec:suppl-interior}

The three editors constrain the overlap and nothing beyond it.
Averaging forces the overlap to agree and leaves the rest of each view as its independent sample; LanPaint resamples the rest of the view given only the overlap.
None of them passes anything outside the overlap to the next camera.
\Cref{fig:suppl-overlap} shows the result on the three front cameras.
Apart from the agreement inside the overlap, the three editors generate each view on its own: each view satisfies the prompt by itself, so every camera gets its own alley, corridor, or fountain, each facing that camera.
With \ours{}, one scene runs through the rig.

The editors are also blind to whatever does not appear in the overlap, such as the lighting or the pattern of the sky: a dim corridor beside a bright one, a clear sky beside a starry one.
With \ours{}, the three cameras agree on these attributes even where they share no pixels.

Three measurements agree (\cref{tab:suppl-interior}).
\begin{itemize}
\item \emph{Averaging keeps the stock sample.} Averaging shares our sampler and seeds, so each of its views can be compared with the same view of stock. Past the strips, its views are 17.3\,dB from stock, as close as the same stock sample generated a second time (17.6\,dB, LanPaint's unedited front camera); ours are 11.4\,dB away, a different image. SyncTweedies can be compared the same way with its own stock: its pipeline (sampler, seeds and initial noise) with the synchronization switched off. Its views are 15.9\,dB from that stock: further than averaging's, yet still far from ours (\cref{fig:suppl-keeps-stock}).
\item \emph{The cameras are as alike as independent ones.} Independent cameras of one prompt each show its typical composition, so their interiors are alike: stock scores a ring similarity of 0.78. The cameras of one scene look in different directions and are less alike: the four panorama methods (SpheRoPE, SphereDiff, PanoWan, CubeComposer), one scene by construction, score 0.48--0.62. All three editors stay at the stock level, within 0.04 of it; ours drops to 0.64, and the 95\% interval of its difference from stock excludes zero.
\item \emph{The overlap's edge becomes a new seam.} Inside each view, the edited overlap meets the unedited rest of the view along the overlap's boundary. We measure the colour step across that boundary ($\Delta E$ between the 8\,px bands on either side); stock, which edits nothing, gives the natural step at that place. Averaging, which shares stock's seeds and everything outside the strips, raises the step by 0.8; SyncTweedies raises it by 2.7, and stays more than twice stock's level after dividing by each view's own column-to-column change (3.38 against 1.47); both intervals exclude zero. The seam between cameras becomes a seam inside each camera. The step also grows with the contrast and detail of the image itself, so it does not rank methods that generate different images (LanPaint, \ours{}).
\end{itemize}
An AI rater (Claude Opus 5.5) compared \ours{} with each editor on the 60 VBench prompts, blind and in random order, two rigs at a time (the middle frame of the three front cameras of each), and chose the rig that looks more like one real scene filmed by three cameras at the same moment.
It preferred \ours{} on 93\% of the prompts against averaging, 88\% against SyncTweedies, and 87\% against LanPaint (95\% Wilson intervals [84, 97], [78, 94], [76, 93]).

\begin{table}[t]
  \centering
  \caption{\textbf{Beyond the overlap}, 60 VBench prompts. Ring similarity: DINOv2 cosine between the interiors of cameras of one video; stock (independent cameras) and the four panorama methods (one scene; range) are the references. Inner-edge step: $\Delta E$ across the overlap's boundary within one view.}
  \label{tab:suppl-interior}
  \footnotesize
  \setlength{\tabcolsep}{4pt}
  \begin{tabular}{l cc}
    \toprule
    Method & Ring similarity & Inner-edge step$\downarrow$ \\
    \midrule
    \textit{Stock} & \textit{0.78} & \textit{2.51} \\
    \textit{Panoramas} & \textit{0.48--0.62} & \textit{0.99--2.60} \\
    \midrule
    Averaging & 0.79 & 3.32 \\
    SyncTweedies & 0.78 & 5.22 \\
    LanPaint & 0.75 & 3.34 \\
    \midrule
    \ours{} (ours) & 0.64 & 2.00 \\
    \bottomrule
  \end{tabular}
\end{table}

\subsection{Averaging the overlap also harms the strip}
\label{sec:suppl-strip}

\begin{figure*}[t]
  \centering
  \makebox[0.2\textwidth]{\small Stock}\makebox[0.2\textwidth]{\small Averaging}\makebox[0.2\textwidth]{\small SyncTweedies}\makebox[0.2\textwidth]{\small LanPaint}\makebox[0.2\textwidth]{\small \ours{} (ours)}\\[1pt]
  \includegraphics[width=\textwidth]{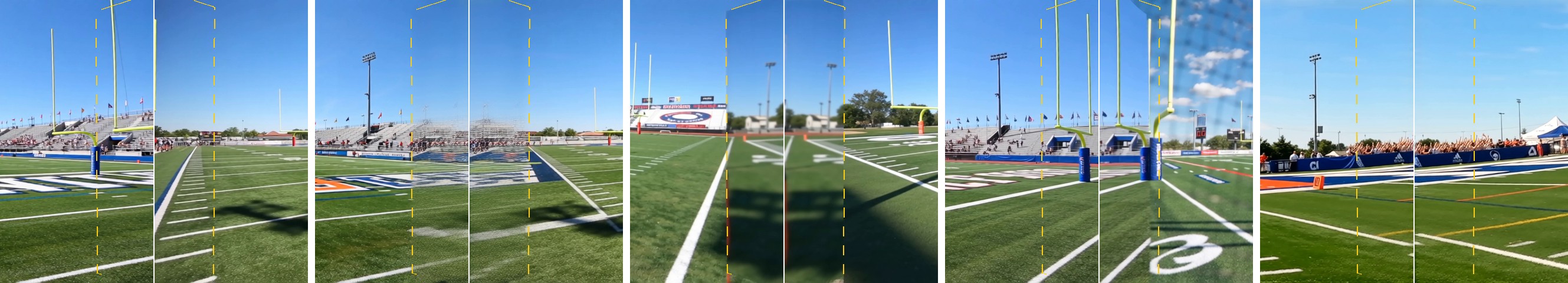}\\[2pt]
  \includegraphics[width=\textwidth]{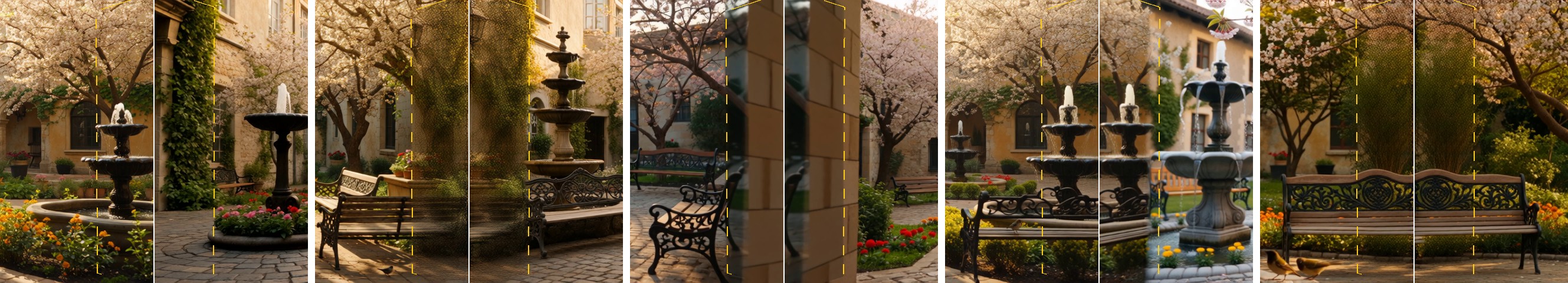}\\[2pt]
  \includegraphics[width=\textwidth]{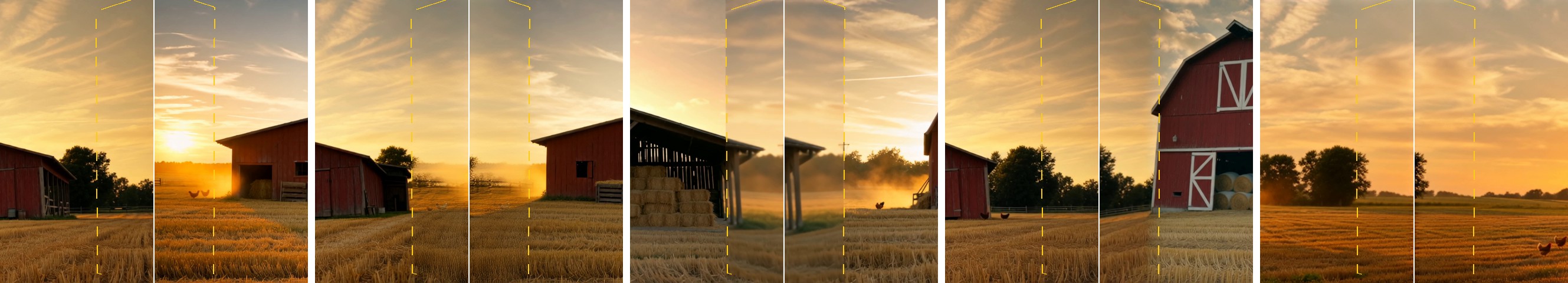}\\[2pt]
  \includegraphics[width=\textwidth]{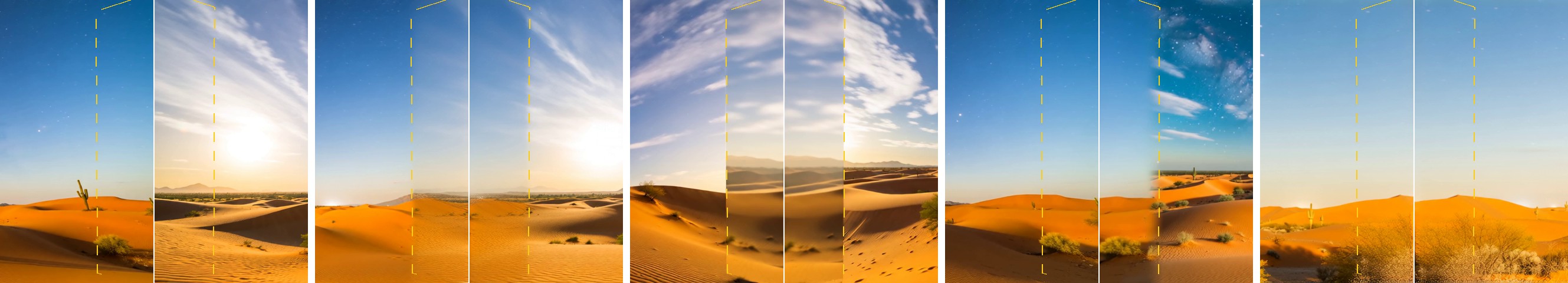}
  \caption{\textbf{The overlap and its edge}, at full resolution: per method, the right part of the front camera and the left part of the front-right camera, first frame; dashed lines bound the overlap in each. Rows: football field, courtyard, barn, desert. Averaging blurs and doubles the overlap (stands, fountain); SyncTweedies leaves the hard outline of its synchronized region (barn, desert); LanPaint matches the overlap and changes right past it (a barn, a second fountain, a starry sky). Ours continues through the overlap (the bench).}
  \label{fig:suppl-overlap-seams}
\end{figure*}

The two averaging methods pay a second price.
Averaging two disagreeing estimates gives a smooth compromise that matches on both sides, so the strip becomes less like an image.
We compare each method's strips with stock's by KID, and its interiors the same way as a control (\cref{tab:suppl-strip}).
The interiors of both averaging methods are close to stock (interior KID 8.0 and 9.1 against stock's 7.8), but their strips are as far from stock as stock blurred by 2\,px, or farther (strip KID 46.8 and 30.3 against 29.2).
Our strips are closer to stock than either: our strip KID is 30.2 lower than averaging's (interval $[-40.1,-22.1]$) and 13.8 lower than SyncTweedies' ($[-22.3,-5.8]$).
LanPaint copies the overlap instead of averaging it and does not pay this price; its strips tie ours.
In the clips (\cref{fig:suppl-overlap-seams}), averaging blurs and doubles the strip and SyncTweedies leaves the hard outline of its synchronized region; LanPaint matches the strip and changes right past it.

\begin{table}[t]
  \centering
  \caption{\textbf{Strip quality}, 60 VBench prompts. KID ($\times10^3$) to held-out stock, for the strips and, as a control, for the interiors; their difference isolates the strip. Stock with blurred strips ($\sigma{=}2$\,px) calibrates the scale.}
  \label{tab:suppl-strip}
  \footnotesize
  \setlength{\tabcolsep}{4pt}
  \begin{tabular}{l ccc}
    \toprule
    Method & Strip$\downarrow$ & Interior & Diff.$\downarrow$ \\
    \midrule
    \textit{Stock} & \textit{6.9} & \textit{7.8} & \textit{$-$0.9} \\
    \textit{Stock, blurred} & \textit{29.2} & \textit{7.8} & \textit{21.4} \\
    \midrule
    Averaging & 46.8 & 8.0 & 38.8 \\
    SyncTweedies & 30.3 & 9.1 & 21.2 \\
    LanPaint & 15.7 & 13.9 & 1.8 \\
    \midrule
    \ours{} (ours) & 16.5 & 10.3 & 6.2 \\
    \bottomrule
  \end{tabular}
\end{table}

\section{Irregular rigs}
\label{sec:suppl-nonuniform}

\begin{figure*}[t]
  \centering
  \setlength{\tabcolsep}{2pt}
  \begin{tabular}{cc}
    \includegraphics[width=0.42\textwidth]{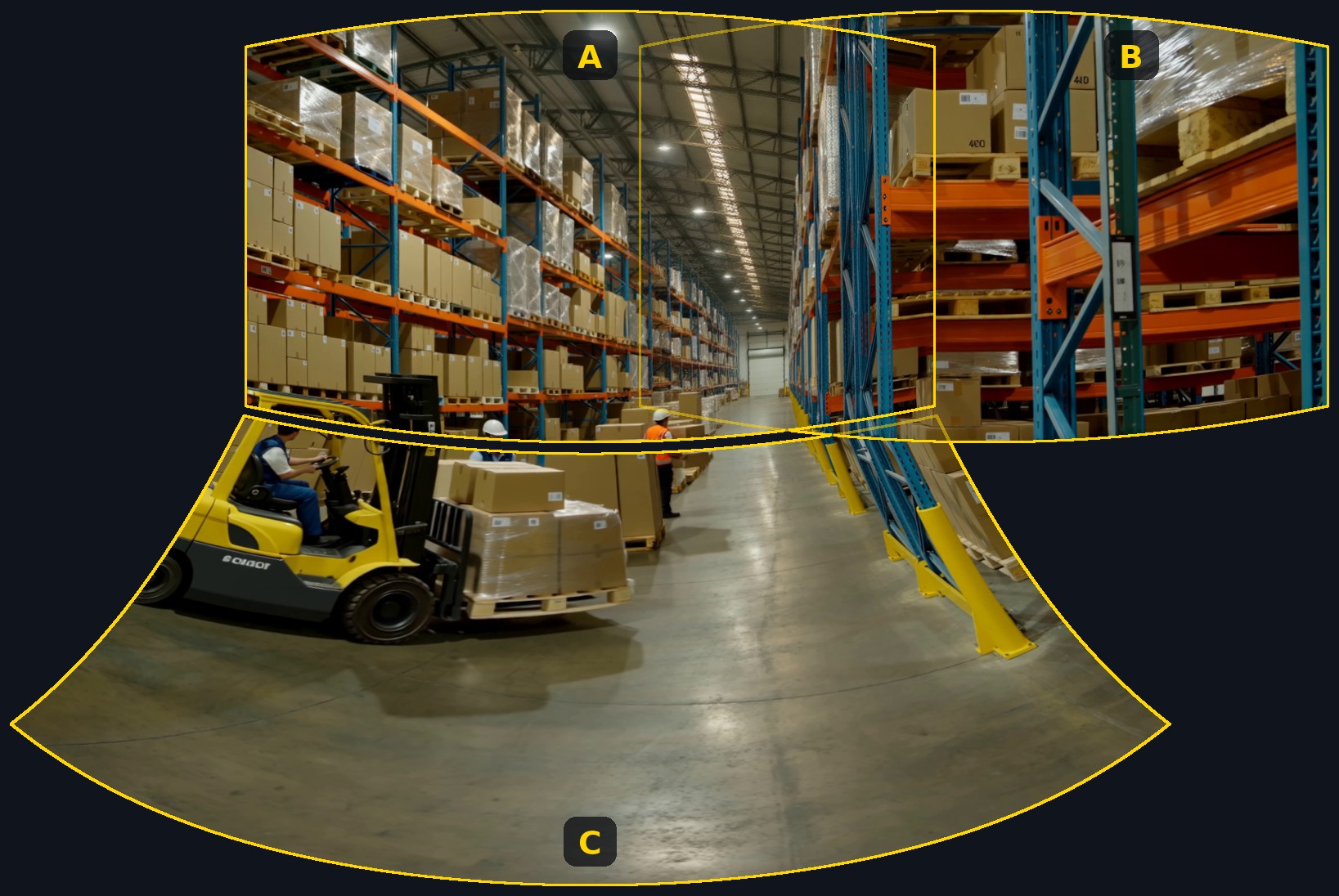} &
    \includegraphics[width=0.42\textwidth]{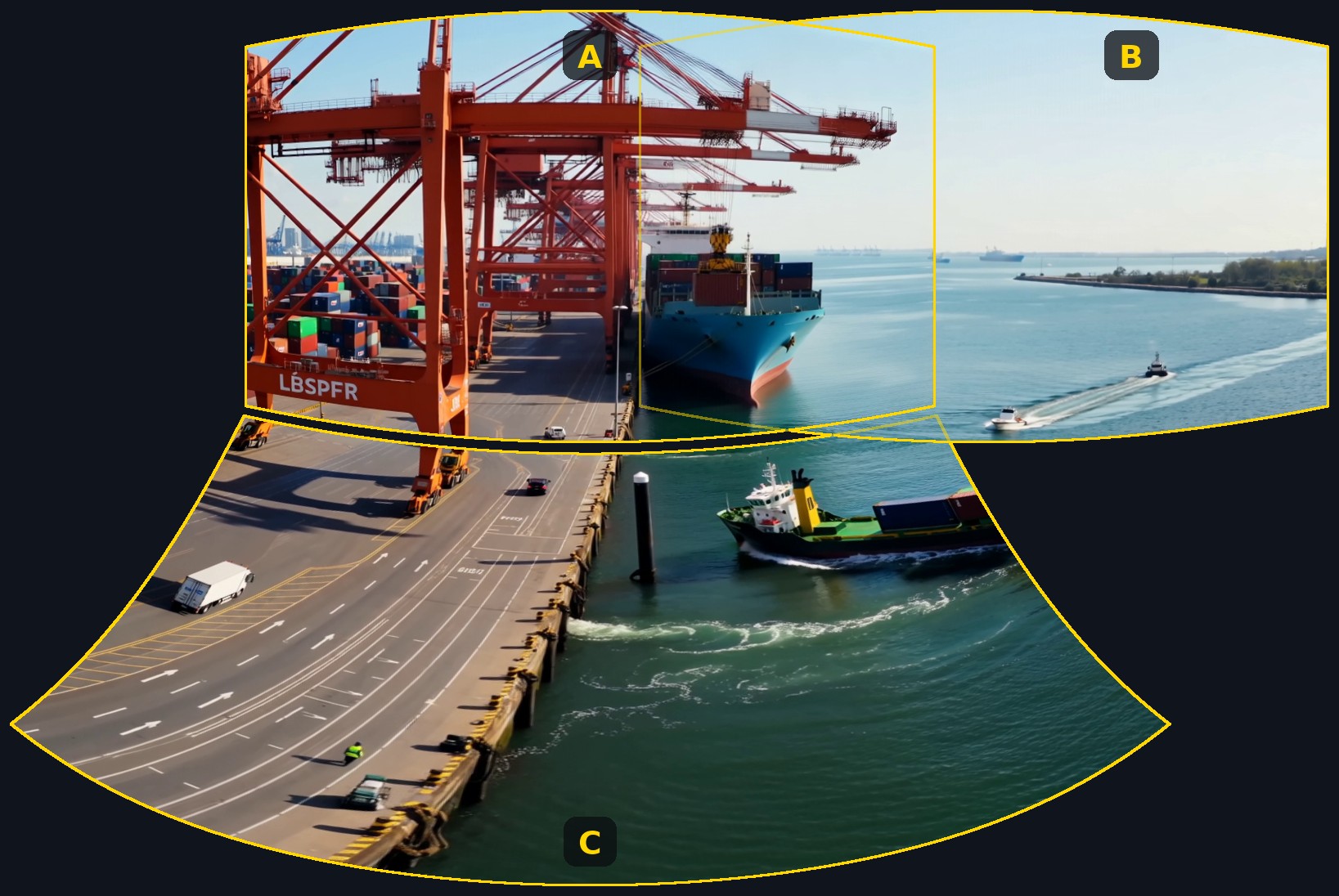} \\
    \small Non-uniform rig: warehouse & \small Non-uniform rig: harbor \\[3pt]
    \includegraphics[width=0.42\textwidth]{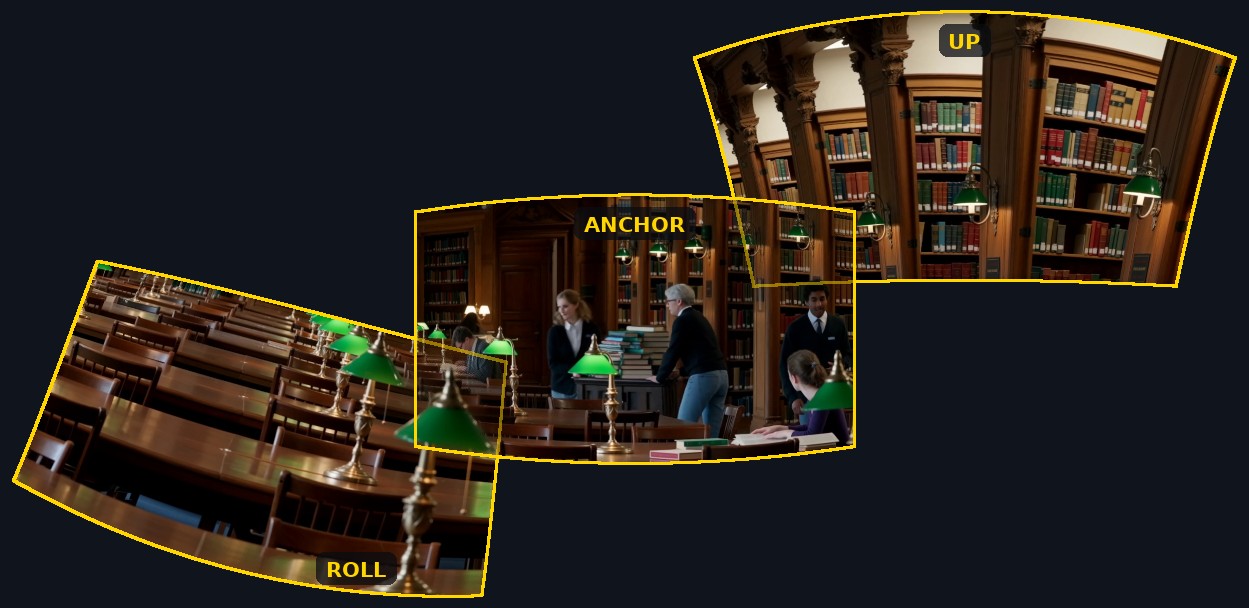} &
    \includegraphics[width=0.42\textwidth]{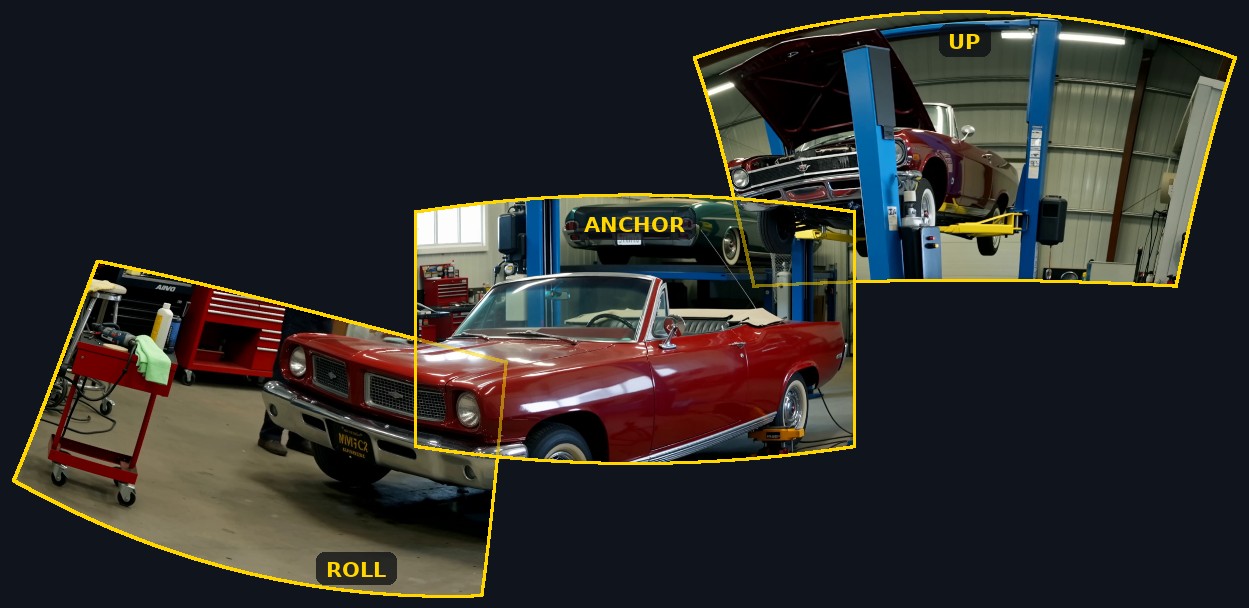} \\
    \small Rolled and tilted rig: reading room & \small Rolled and tilted rig: car garage \\
  \end{tabular}
  \caption{\textbf{Irregular rigs}, \ours{}: three cameras stitched by their rotations into one panorama, each camera outlined. Top, the non-uniform rig: \textsc{A} looks ahead, \textsc{B} is turned $40^\circ$ right and shares a strip with \textsc{A}, \textsc{C} is pitched $45^\circ$ down and shares no pixel with \textsc{A}. Bottom, the rolled and tilted rig: \textsc{ROLL} is turned $50^\circ$ left, pitched $15^\circ$ down, and rolled $15^\circ$; \textsc{UP} is turned $45^\circ$ right and tilted $25^\circ$ up; each shares only a corner with \textsc{ANCHOR}. Middle frame. More video demos on the project page.}
  \label{fig:suppl-nonuniform}
\end{figure*}

The rigs so far are regular: cameras turned about the vertical axis by equal steps, closing a ring.
Rig attention needs only the rotation between each pair of cameras, so the rig can be irregular.
Placement uses only the cameras' rotations and intrinsics: it is exact for cameras that share an optical centre, as here, and approximate for small offsets such as nuScenes'; wide baselines would need depth (main paper, Limitations).
On a ring each camera reads its two neighbours; with three cameras, as here, each camera reads both others.
In \cref{fig:suppl-nonuniform} we demonstrate \ours{} using a \emph{non-uniform rig}: three $70^\circ{\times}44^\circ$ cameras with one optical centre: \textsc{A} looks ahead, \textsc{B} is turned $40^\circ$ to the right, and \textsc{C} is pitched $45^\circ$ down.
\textsc{A} and \textsc{B} share a strip $30^\circ$ wide; \textsc{A} and \textsc{C} share no ray, about $1^\circ$ apart; \textsc{B} and \textsc{C} share only a sliver at a corner.
The cameras do not close a ring, and each pair is related differently.
A second, \emph{rolled and tilted rig} has three $60^\circ{\times}37^\circ$ cameras with one optical centre: \textsc{ANCHOR} looks ahead, \textsc{ROLL} is turned $50^\circ$ to the left, pitched $15^\circ$ down, and rolled $15^\circ$ about its axis, and \textsc{UP} is turned $45^\circ$ to the right and tilted $25^\circ$ up.
\textsc{ROLL} and \textsc{UP} each share only a corner with \textsc{ANCHOR}, about 9\% of either view, and nothing with each other, and \textsc{ROLL}'s horizon is not level with \textsc{ANCHOR}'s.
\Cref{fig:suppl-nonuniform} shows the cameras of both rigs stitched by their rotations.
The shelves and the shoreline continue from \textsc{A} into \textsc{B} through the strip, and the floor and the quay continue from \textsc{A} into \textsc{C}, where no pixel is shared.
On the rolled and tilted rig, the desks, the lamps, and the red car continue from \textsc{ANCHOR} into the rolled view of \textsc{ROLL}, and the bookshelves and the lift continue up into \textsc{UP}.

\section{A rig without shared edges}
\label{sec:suppl-narrow}

\begin{figure*}[t]
  \centering
  \includegraphics[width=0.8\textwidth]{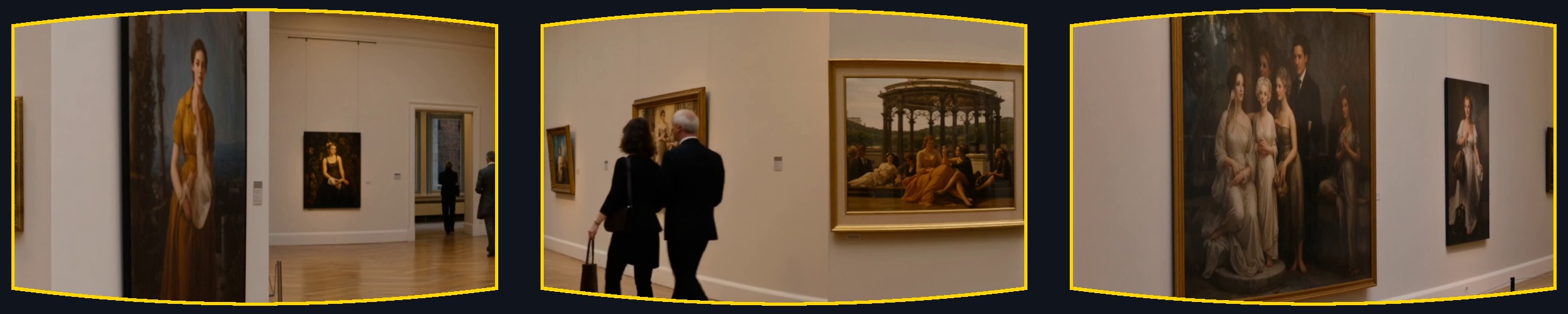}\\[3pt]
  \includegraphics[width=0.8\textwidth]{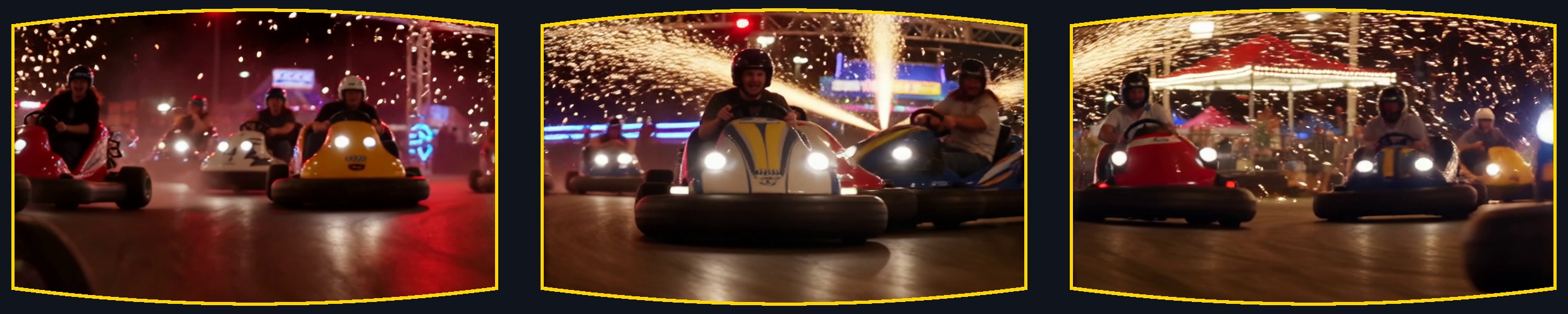}\\[3pt]
  \includegraphics[width=0.8\textwidth]{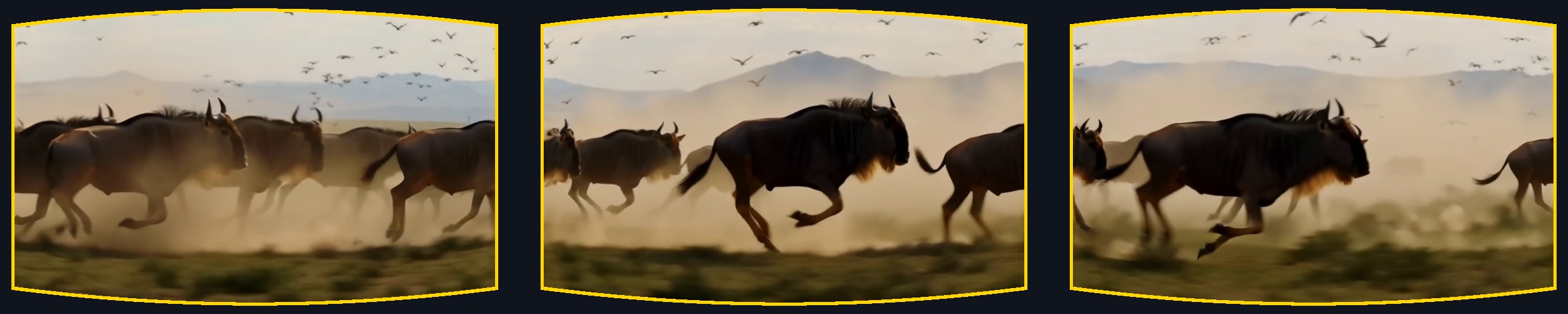}
  \caption{\textbf{Narrow rig}, \ours{}: the front-left, front, and front-right cameras ($55^\circ$ each, $60^\circ$ apart) stitched by their rotations into one equirectangular panorama, each camera outlined; the dark gaps between them are the $5^\circ$ wedges no camera sees. Middle frame of three prompts: art gallery, bumper cars, stampede. More video demos on the project page.}
  \label{fig:suppl-narrow}
\end{figure*}

The no-overlap rig of \mainref{sec:nooverlap} still tiles a panorama: neighbouring image edges abut.
The \emph{narrow rig} removes that too.
Its six co-centred $55^\circ$ cameras are turned $60^\circ$ apart, so a wedge of about $5^\circ$ between neighbours is seen by no camera: the views never meet, and there is no seam to score.
Rig attention places each neighbour past the reader's edge as before, now with the gap included in the offset.
Methods that act on shared pixels, such as the overlap editors of \cref{sec:suppl-overlap}, have nothing to act on here.
\Cref{fig:suppl-narrow} shows the three front cameras stitched by their rotations, with the unseen wedges left dark.
Walls, floors, lights, and the horizon continue across the wedges, and in the videos a figure that leaves one camera reappears in the next a few frames later, after crossing the unseen wedge.

\section{\chg{Shared attention without placement}}
\label{sec:suppl-plain-join}

\chg{Shared attention} (\mainref{sec:ablations}) lets each camera read its neighbours' keys and values at their native positions.
It is a common training-free coupling on backbones whose attention has no positional encoding~\cite{rombach2022high,podell2024sdxl}: across a batch of images~\cite{tewel2024consistory,hertz2024stylealigned,cao2023masactrl,zhou2024storydiffusion}, across the frames of a video~\cite{khachatryan2023text2videozero}, and across the cameras of a rig or the faces of a cube~\cite{jeong2026frozendrive,huang2025dreamcube}, the latter also on SANA~\cite{xie2025sana}, a transformer whose position lives in convolutions.
On Wan it does not couple the rig; the views copy one another.

\paragraph{Why it copies.}
In a U-Net or in SANA, position enters through convolutions inside each view, and attention compares content only: a neighbour's tokens are extra context with no place in the reader's frame.
Wan's self-attention instead rotates queries and keys by the frame, row, and column of each token, and every camera uses the same coordinates.
\chg{With shared attention,} a neighbour's token at row $i$ and column $j$ therefore carries the same rotation as the reader's own token at $(i, j)$: to the reader, the neighbour lies on top of its own frame, not beside it.
Identical frames are then a fixed point of the joint update: reading a copy of oneself at one's own positions duplicates every key and value, which leaves the attention output unchanged.
Rig attention removes the collision by placing each neighbour token where its ray lands in the reader's grid, or continuing the neighbour's grid past the edge (\mainref{eq:placement}), so the offset between reader and neighbour encodes the rig.

\paragraph{Measurements.}
\Cref{tab:suppl-plain-join} adds the similarity of the interiors, the regions of neighbouring cameras that no overlap covers, to the ablation of \mainref{tab:ablation}.
Cameras that look in different directions see different things, so the interiors of one scene are less alike than those of independent cameras of one prompt.
\chg{Shared attention} goes the other way: its interiors are more alike than stock's (DINOv2 cosine 0.963 against 0.781) while TSED stays at zero, which is what copied frames produce; placement brings them below stock (0.635 for one shift, 0.621 for ours).
The copies also show in the matches: a median of 213 SIFT~\cite{lowe2004distinctive} matches per camera pair and frame, against 16 for stock, and none with a median epipolar error below 8\,px, the TSED threshold.
Reading all five other cameras instead of two changes little (TSED 0.002, interior cosine 0.976).
Copying also costs per-view quality (MUSIQ 0.497 against 0.702): the copies are blurred and washed out (\cref{fig:suppl-plain-join}).

\begin{table}[t]
  \centering
  \caption{\textbf{\chg{Shared attention}}, overlap rig, 60 VBench prompts; the rows of \mainref{tab:ablation} with the interior similarity (DINOv2 cosine between the interiors of neighbouring cameras).}
  \label{tab:suppl-plain-join}
  \small
  \setlength{\tabcolsep}{4pt}
  \resizebox{\columnwidth}{!}{%
  \begin{tabular}{l cccc}
    \toprule
    & MEt3R$\downarrow$ & TSED$\uparrow$ & Interior & MUSIQ$\uparrow$ \\
    \midrule
    \textit{Stock} & \textit{0.588} & \textit{0.000} & \textit{0.781} & \textit{0.702} \\
    \chg{Shared attention} & 0.567 & 0.000 & 0.963 & 0.497 \\
    One shift & 0.292 & 0.483 & 0.635 & 0.631 \\
    \ours{} (ours) & 0.254 & 0.745 & 0.621 & 0.627 \\
    \bottomrule
  \end{tabular}}
\end{table}

\begin{figure*}[t]
  \centering
  \setlength{\tabcolsep}{1pt}
  \begin{tabular}{rcc}
    & \small Alpine village & \small Tokyo at night \\
    \rotatebox{90}{\makebox[0.111\textwidth][c]{\scriptsize Stock}} &
    \includegraphics[width=0.475\textwidth]{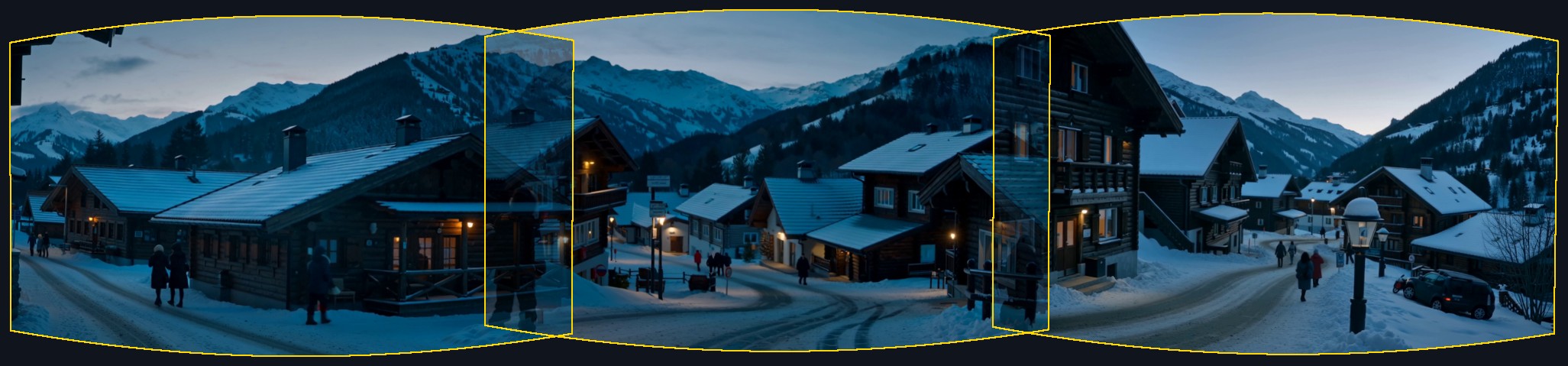} &
    \includegraphics[width=0.475\textwidth]{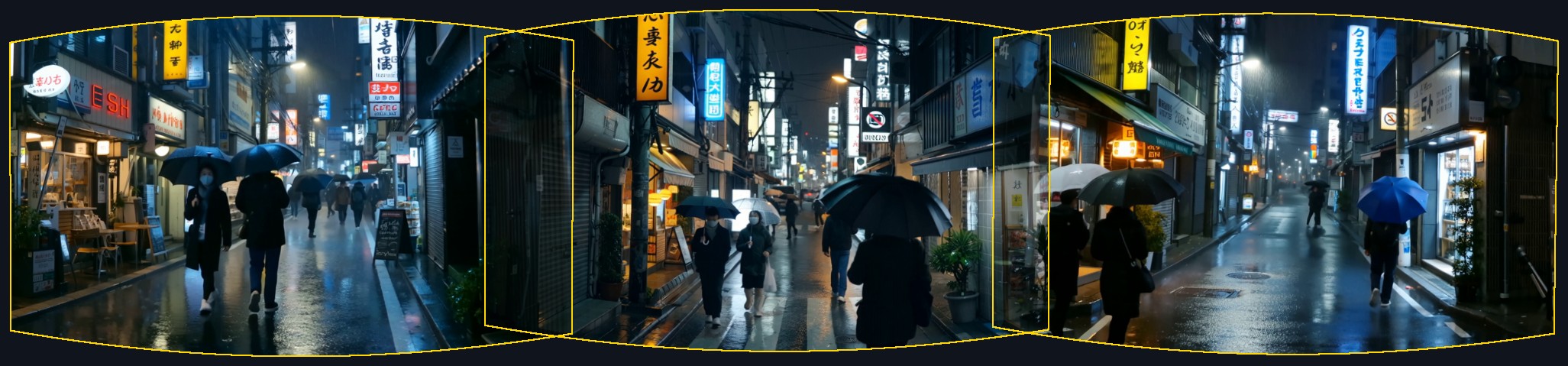} \\
    \rotatebox{90}{\makebox[0.111\textwidth][c]{\scriptsize \chg{Shared attention}}} &
    \includegraphics[width=0.475\textwidth]{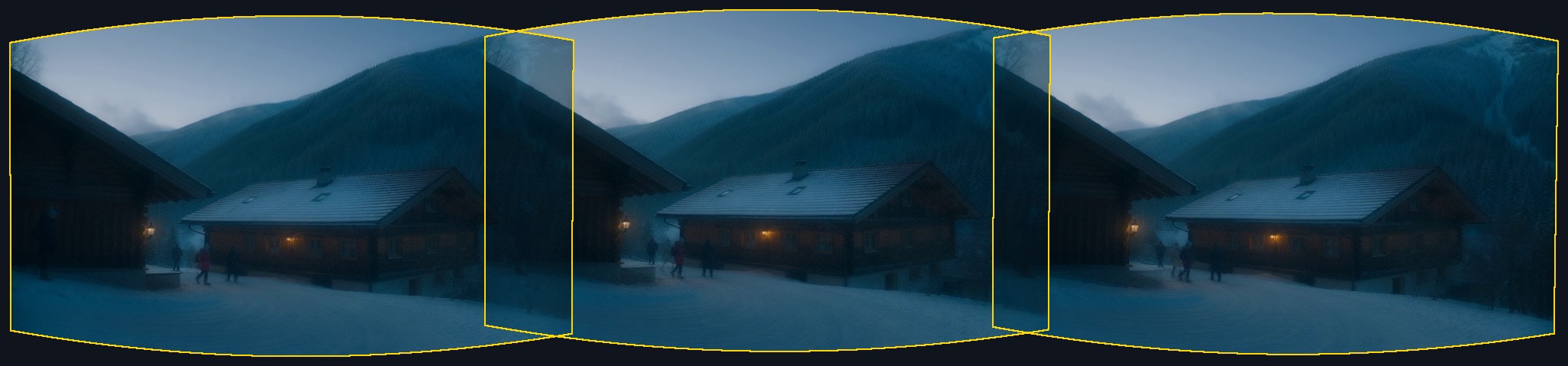} &
    \includegraphics[width=0.475\textwidth]{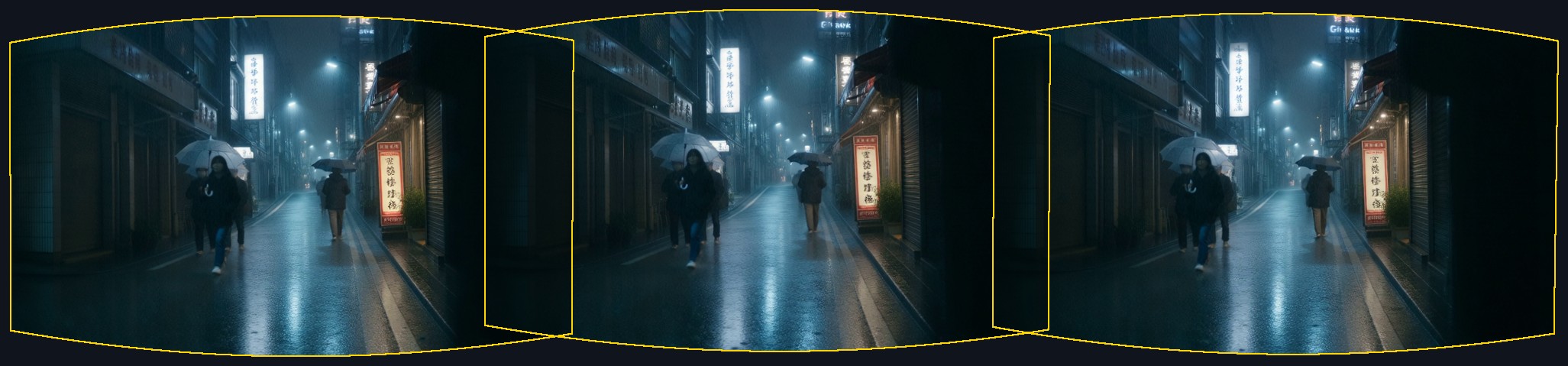} \\
    \rotatebox{90}{\makebox[0.111\textwidth][c]{\scriptsize Ours}} &
    \includegraphics[width=0.475\textwidth]{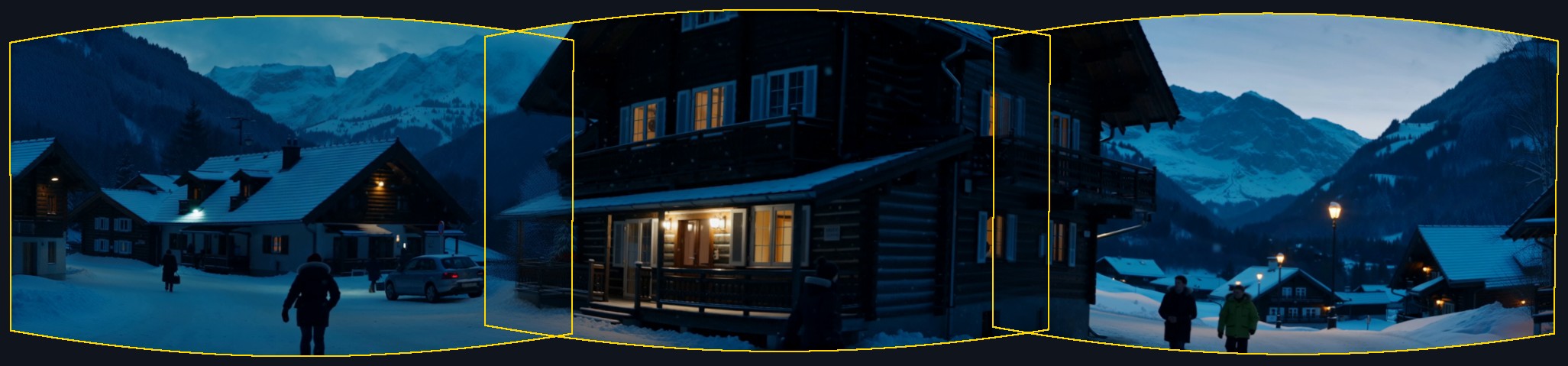} &
    \includegraphics[width=0.475\textwidth]{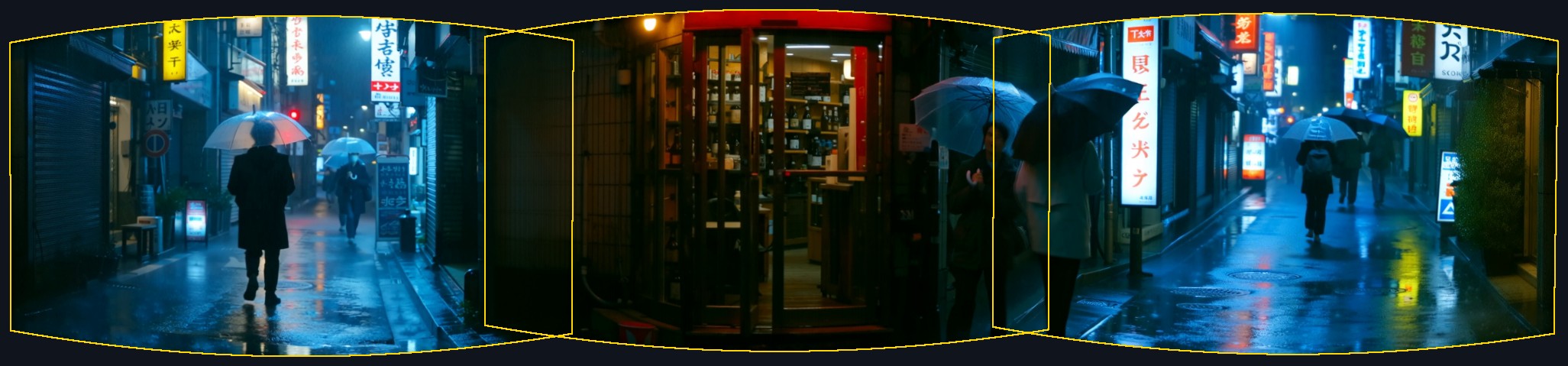} \\
  \end{tabular}
  \caption{\textbf{\chg{Shared attention}}, the three front cameras of the overlap rig (front left, front, front right) stitched by their rotations, the same seeds, middle frame. Stock gives three unrelated views. \chg{Shared attention}, whose neighbours keep their native positions, copies one blurred picture into every camera: the same cabin, the same lantern-lit street. Rig attention gives three views of one scene. More video demos, with all six cameras, on the project page.}
  \label{fig:suppl-plain-join}
\end{figure*}

\begin{figure*}[t]
  \centering
  \includegraphics[width=0.8\textwidth]{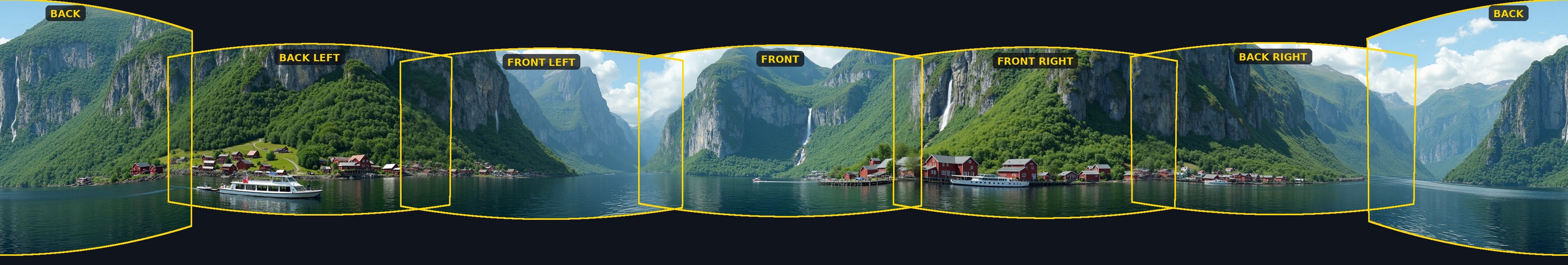}\\[2pt]
  \includegraphics[width=0.8\textwidth]{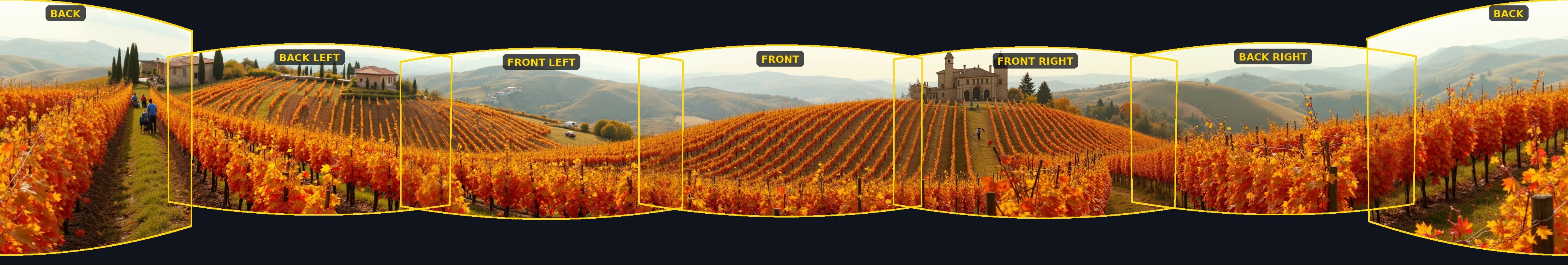}\\[2pt]
  \includegraphics[width=0.8\textwidth]{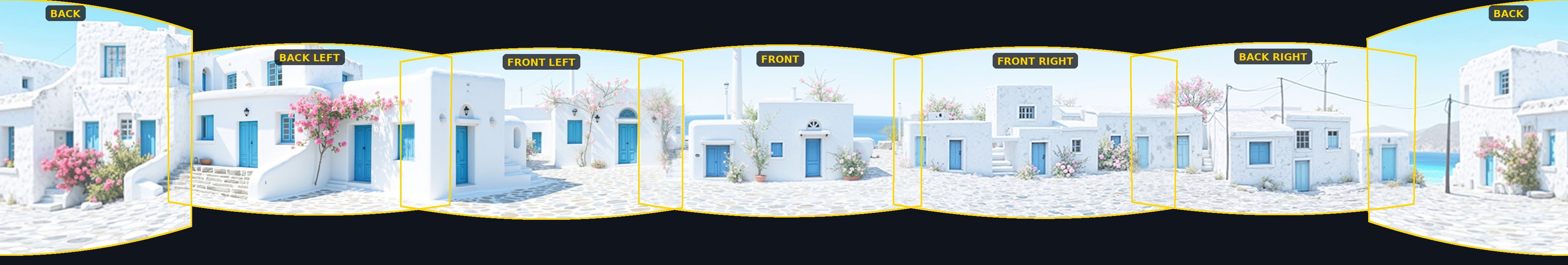}
  \caption{\textbf{FLUX.1-dev with rig attention} on the overlap rig of \cref{sec:suppl-overlap}, three prompts not seen in development, the six images of each stitched by rotation: fjord, vineyard, Greek village. More prompts on the project page.}
  \label{fig:suppl-flux}
\end{figure*}

\begin{figure*}[t]
  \centering
  \setlength{\tabcolsep}{1pt}
  \begin{tabular}{rcc}
    & \scriptsize Fishing village & \scriptsize Train station \\
    \rotatebox{90}{\makebox[0.091\textwidth][c]{\scriptsize Wan2.2}} &
    \includegraphics[width=0.475\textwidth]{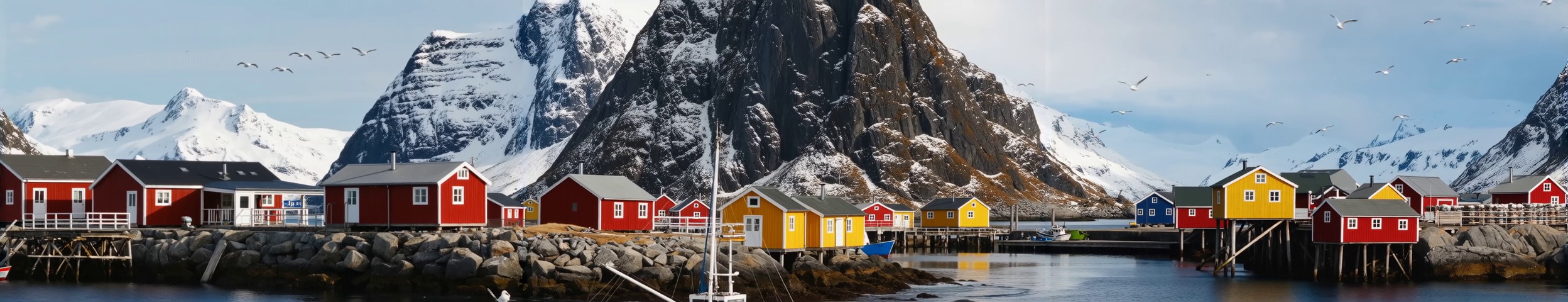} &
    \includegraphics[width=0.475\textwidth]{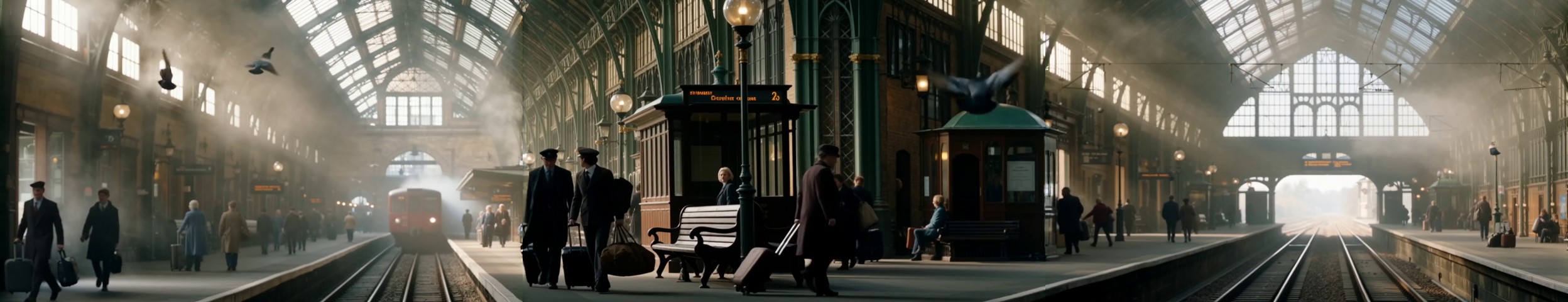} \\
    \rotatebox{90}{\makebox[0.085\textwidth][c]{\scriptsize LTX-2.3}} &
    \includegraphics[width=0.475\textwidth]{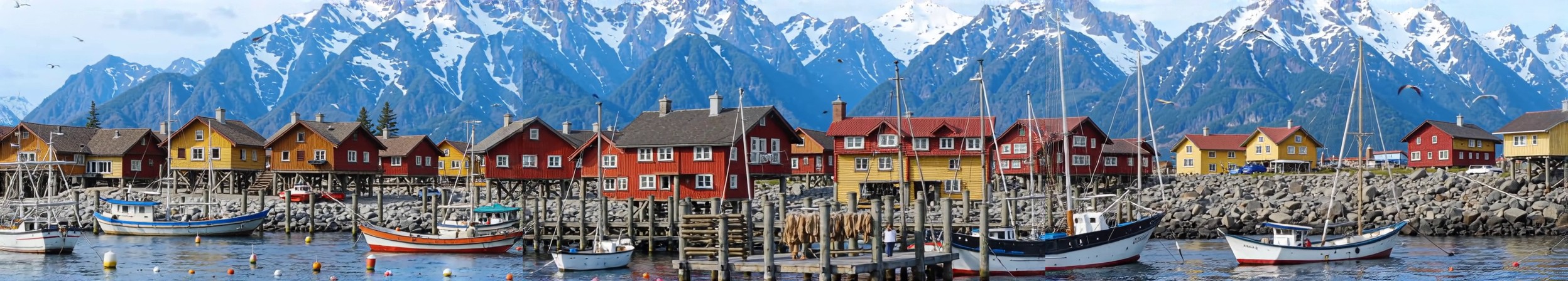} &
    \includegraphics[width=0.475\textwidth]{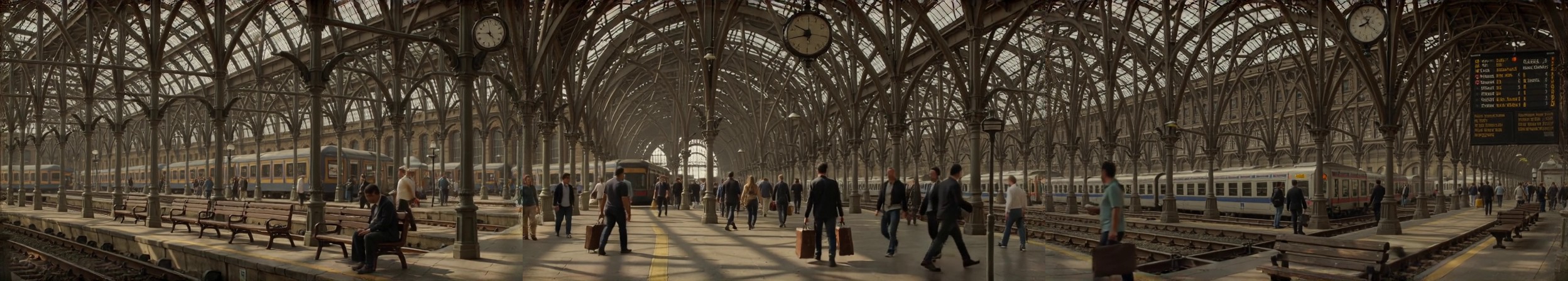} \\
    \rotatebox{90}{\makebox[0.091\textwidth][c]{\scriptsize LongCat}} &
    \includegraphics[width=0.475\textwidth]{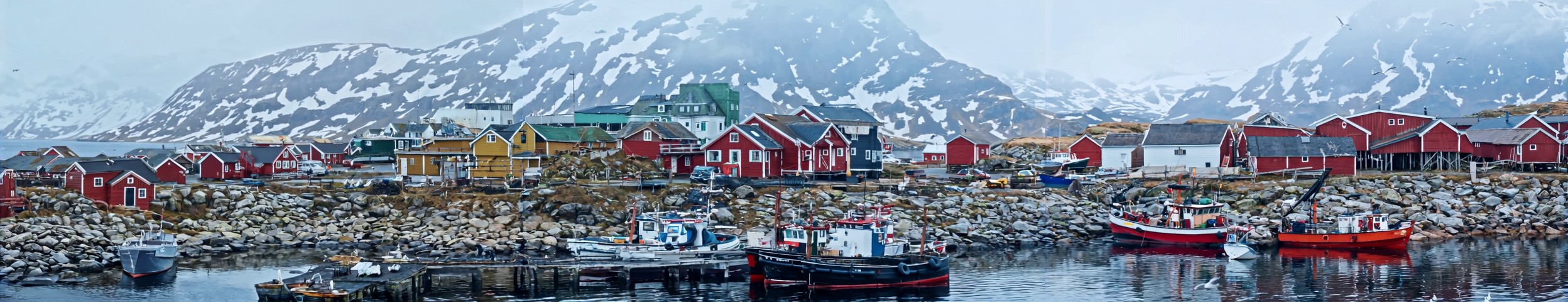} &
    \includegraphics[width=0.475\textwidth]{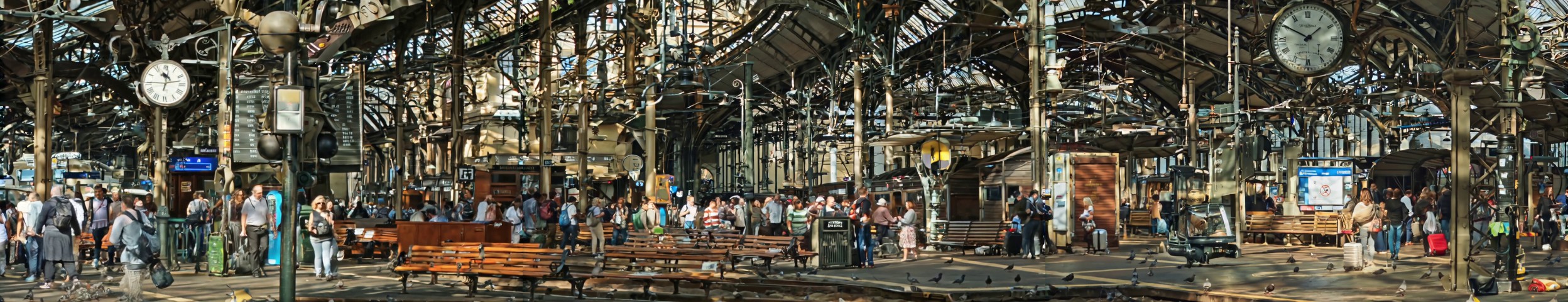} \\
  \end{tabular}
  \caption{\textbf{Rig attention on three video backbones}, the same prompts and seeds, the three front cameras of the no-overlap ring (front left, front, front right) side by side, middle frame. The cabins, the shore and the mountains, and the station's roof and platforms continue across the seams on every backbone. More video demos on the project page.}
  \label{fig:suppl-backbones}
\end{figure*}

\section{Other backbones and modalities}
\label{sec:suppl-beyond}

\subsection{Text-to-image}
\label{sec:suppl-flux}

FLUX.1-dev~\cite{flux2024} has no time axis, so the rotary positions of \mainref{sec:transfer} contain only rows and columns, and the same placement applies to them.
\Cref{fig:suppl-flux} shows ours on the overlap rig of \cref{sec:suppl-overlap}, on three prompts not seen in development: the shore and the cliffs, the rows of vines, and the streets continue from one camera into the next.
The overlaps agree in layout, not to the pixel.

\subsection{Text-to-audio}
\label{sec:suppl-audio}

LTX-2.3~\cite{hacohen2026ltx} generates audio only, 121 latent frames (about 5\,s), with its own prompt handling, guidance, and 40 steps.
Two streams of the same prompt, from different noise, are played as the left and right ear.
Coupled, each stream's audio self-attention also reads the other's keys and values in one softmax, with placement the identity on the time axis.
Uncoupled, the same two noises are generated separately.
\Cref{tab:suppl-audio} reports the peak correlation of the two streams' loudness envelopes (dB, 10\,ms frames, 50\,dB floor).
Coupling raises it on every prompt and in all ten prompt and seed pairs, from 0.291 to 0.742 pooled.
On some prompts and seeds it costs quality in each stream, the audio form of the trade-off that the camera rigs also show.

With co-timed streams the placement is the identity, so this coupling is a joint softmax over both streams.
To test rig attention with a placement that is not the identity, we place one stream 40\,ms (about one latent step) ahead of the other, in either direction, on 20 percussive and 10 continuous prompts with two seeds each; these are the clips on the project page's supplementary page.
The streams still share one scene: loudness correlation rises from 0.125 to 0.47 and from 0.115 to 0.61, higher in 68 of 80 and 37 of 40 pairs, while their waveforms stay uncorrelated (0.1), so neither copies the other.
The measured lead does not reliably follow the shift (slope 0.33 on the percussive prompts, 95\% CI $-0.18$ to $0.76$), as 40\,ms is a single latent step.

\begin{center}
  \begin{minipage}{\linewidth}
  \centering
  \captionsetup{type=table}
  \caption{Loudness correlation between two LTX-2.3 audio streams, mean over two seeds. \fst{Higher} of the two in blue.}
  \label{tab:suppl-audio}
  \small
  \begin{tabular}{l cc c}
    \toprule
    Prompt & Uncoupled & Coupled & Coupled higher \\
    \midrule
    Ball & 0.206 & \fst{0.594} & 2 of 2 \\
    Glass & $-0.002$ & \fst{0.772} & 2 of 2 \\
    Knocks & 0.940 & \fst{0.993} & 2 of 2 \\
    Snare & 0.134 & \fst{0.892} & 2 of 2 \\
    Steps & 0.176 & \fst{0.457} & 2 of 2 \\
    \midrule
    All & 0.291 & \fst{0.742} & 10 of 10 \\
    \bottomrule
  \end{tabular}
  \end{minipage}
\end{center}

\subsection{Other video backbones}
\label{sec:suppl-backbones}

Rig attention is not specific to Wan.
We ran it, with the same placement (\mainref{eq:placement}) and nothing tuned per backbone, on two more text-to-video transformers with rotary positions, on 20 prompts, with the same seeds on every backbone, and the no-overlap ring of \mainref{sec:nooverlap}: LTX-2.3 22B~\cite{hacohen2026ltx} and LongCat-Video 13.6B~\cite{meituanlongcatteam2025longcatvideotechnicalreport}, next to Wan2.2-T2V-A14B~\cite{wan2025wan}.
Only the reading of each model's rotary positions changes; the rig, the rays, and the neighbour graph are the same.
Wan2.2 and LongCat-Video generate 49 frames at 480$\times$832 (40 and 50 steps); LTX-2.3 generates 49 frames at 448$\times$832 in its two stages, a half-resolution pass (40 steps) and a refinement after its $2{\times}$ spatial upsampler, with the ring open in both and the rays pooled to each stage's token grid.
On one H100 per camera, a video takes 418\,s on Wan2.2, 55\,s on LTX-2.3, and 552\,s on LongCat-Video, with 38.5, 60.4, and 46.4\,GB of peak GPU memory.
\Cref{fig:suppl-backbones} shows two of the prompts: on every backbone the scene continues from one camera into the next, while each view keeps the look of its backbone.

\section{Metrics}
\label{sec:suppl-metrics}

\paragraph{Seams.}
On the no-overlap rig, the left image edge of each camera abuts the right image edge of its neighbour, row for row: both edges lie $30^\circ$ from their optical axes, so a pixel $k$ columns from the edge on one side meets the pixel $k$ columns from the edge on the other, and no resampling is needed.
All seam scores are taken over the six seams and eight frames (0, 7, 14, 21, 27, 34, 41, 48).
\emph{Seam correlation} is the Pearson correlation, over the 480 rows, of the mean grey levels of the 8\,px bands on the two sides of a seam.
\emph{Seam margin} subtracts the same correlation for a non-adjacent control, the right edge of camera $c{-}1$ against the left edge of camera $c{+}2$: same scene and style, wrong geometry, so a shared horizon or a flat sky alone does not score.
\emph{Gradient correlation} is the correlation of the row derivatives of the two band profiles; it is high when edges continue across the seam.
The \emph{L1 ratio} is the mean absolute RGB jump across the seam over the mean jump between adjacent columns inside each view, and $\Delta E$ is the CIE76 distance between the mean Lab colours of the two bands.

\paragraph{Validation.}
The seam scores were checked on known cases: panoramas of PanoWan, SphereDiff, CubeComposer, and SpheRoPE cut into the rig, which are continuous by construction, and the same cuts with the cameras shuffled across prompts, which are not.
The continuous cuts score seam correlation 0.82--0.91, margin 0.72--0.80, L1 ratio 1.5--2.8, and $\Delta E$ 1--3; the shuffled cuts score $-0.02$--$0.15$, $-0.09$--$0.07$, 25--83, and 24--40.
The L1 ratio of a continuous cut is about 2 rather than 1 because each view is encoded separately.
DINOv2 similarity between views was also tested and rejected as a ranking metric: independent cameras of one prompt score highest, since each repeats the same prompt-typical composition.

\paragraph{All seam scores.}
\Cref{tab:suppl-seams} gives all five seam scores on the no-overlap rig.
It reports the seam alone, where the canvases lead: they paint one image and cut it, so their seams are continuous by construction.
The same canvas costs them per-view quality, which this table does not show (view MUSIQ 0.319--0.476, against 0.644 for \ours{}; \mainref{tab:nooverlap}).
On the validation scale above, \ours{} is close to the continuous cuts and far from the shuffled ones (L1 ratio 4.5 and $\Delta E$ 4.6, against 1.5--2.8 and 1--3 continuous and 25--83 and 24--40 shuffled), and its positive margin (0.52) shows that the match is geometric, not a shared horizon or sky.
The overlap-editing methods and SynCamMaster score as shuffled cuts do.

\begin{center}
  \begin{minipage}{\linewidth}
  \centering
  \captionsetup{type=table}
  \caption{All seam scores, no-overlap rig, 60 VBench prompts. Seam scores only; per-view quality is in \mainref{tab:nooverlap}. $^\dagger$~fine-tuned.}
  \label{tab:suppl-seams}
  \small
  \setlength{\tabcolsep}{2.6pt}
  \begin{tabular}{l ccccc}
    \toprule
    Method & Corr.$\uparrow$ & Margin$\uparrow$ & Grad.$\uparrow$ & L1 ratio$\downarrow$ & $\Delta E\downarrow$ \\
    \midrule
    SpheRoPE & 0.821 & 0.636 & 0.628 & 1.59 & 2.56 \\
    SphereDiff & 0.883 & 0.899 & 0.550 & 2.28 & 0.89 \\
    PanoWan$^\dagger$ & 0.933 & 0.698 & 0.686 & 2.82 & 1.62 \\
    CubeComposer$^\dagger$ & 0.861 & 0.560 & 0.583 & 1.76 & 5.92 \\
    \midrule
    SyncTweedies & 0.237 & 0.001 & 0.001 & 18.08 & 15.81 \\
    LanPaint & 0.266 & 0.009 & 0.006 & 18.77 & 15.39 \\
    SynCamMaster$^\dagger$ & 0.152 & $-0.083$ & 0.005 & 17.51 & 16.04 \\
    \midrule
    \ours{} (ours) & 0.824 & 0.523 & 0.391 & 4.48 & 4.62 \\
    \bottomrule
  \end{tabular}
  \end{minipage}
\end{center}

\paragraph{Per-view quality and text.}
MUSIQ~\cite{ke2021musiq} (SPAQ, VBench imaging quality) and CLIP-IQA+~\cite{wang2023clipiqa} are computed on each whole view, and on the 160\,px strip at each of its two shared edges (edge strip).
On the no-overlap rig, the CLIP score is the cosine of CLIP ViT-L/14~\cite{radford2021clip} between the prompt and the normalized sum of the embeddings of each view's left and right halves, so that the whole view is covered.

\paragraph{Keypoint matching.}
KPM~\cite{wang2024driving} scores cross-view consistency by matching neighbouring cameras; we count matched pixels as SynCamMaster~\cite{bai2024syncammaster} does and keep the part of them the rig allows.
For each pair of neighbouring cameras and each sampled frame, GIM-DKM~\cite{shen2024gim} gives dense correspondences in both directions; a correspondence counts when its certainty exceeds 0.05 and both ends fall inside the images, and it is rig-consistent when its symmetric epipolar distance under the calibration is below a tolerance.
KPM$_4$ is the share of matched pixels that are rig-consistent at 4\,px; KPM$_8$ is the number of pixels rig-consistent at 8\,px over the number of pixels of the image.
The first measures whether the matches agree with the rig; the second also counts how much of the view is matched, which the narrow overlap of a driving rig keeps small (0.065 for real video).
Both are averaged over the frames and pairs.

\paragraph{Overall.}
The Overall score of \mainref{tab:nooverlap} combines metrics of different scales and directions.
Each metric $k$ is min-max normalized over the eight compared methods, $z_{m,k} = (s_{m,k} - \min_{m'} s_{m',k}) / (\max_{m'} s_{m',k} - \min_{m'} s_{m',k})$, and replaced by $1 - z_{m,k}$ where lower is better, so that the best method scores 1 and the worst 0; stock is a reference and is left out.
The normalized scores are averaged within each group: seams (seam and gradient correlation), per-view quality (MUSIQ and CLIP-IQA+), and text (CLIP score).
Overall is the mean of the three group scores, so each group weighs the same however many metrics it has; \ours{}, for example, scores 0.72 on seams, 0.81 on per-view quality, and 0.87 on text, for 0.80.
A method therefore scores high only if it both joins the views and keeps them good, which no single metric rewards.
\dnew{The ranking does not hinge on equal weights: \ours{} ranks first whenever each group receives at least a quarter of the weight, when the text group is dropped (0.76 against 0.61 for CubeComposer), and under z-score instead of min-max normalization.
It loses only when one group dominates: seams alone favour PanoWan, and per-view quality alone the overlap-editing methods.}
The seam and per-view quality group scores are the axes of \mainref{fig:tradeoff}.
The user-study Overall applies the same rule to the two mean ratings, consistency and per-view quality, each normalized over the methods; for the AI raters, separately per rater.
\dnew{In the user study, \ours{} ranks first for any weight on consistency between 0.1 and 0.85.}
Since the normalization is relative to the compared methods, Overall ranks methods within one table and is not comparable across tables.

\paragraph{Overlap-rig metrics.}
The \emph{overlap} of a camera with a neighbour is the set of its pixels whose rays at infinity land in the neighbour's image, bounded row by row; the \emph{strip} is the band of columns it covers, widened about its centre to at least 160\,px; the \emph{interior} is the band between a camera's two strips.
All scores use the eight frames above and every pair of neighbouring cameras.
\emph{Strip KID} is the unbiased kernel inception distance (Inception-v3 pool features, cubic kernel) between a method's strip tiles (each strip cut into three tiles of 160 rows) and those of stock, with prompts resampled with replacement and split in halves, so that stock is scored against its own held-out half; \emph{interior KID} does the same for one interior crop per camera.
\emph{Ring similarity} is the DINOv2 cosine between the interiors of two cameras of one video at the same frame, averaged over the pairs one, two, and three cameras apart.
The \emph{inner-edge step} is the CIE76 $\Delta E$ between the mean colours of the 8\,px bands on either side of the overlap's boundary, within one view.

\section{User study}
\label{sec:suppl-user-study}

\begin{figure*}[t]
  \centering
  \setlength{\tabcolsep}{3pt}
  \begin{tabular}{cc}
    \includegraphics[height=0.31\textwidth]{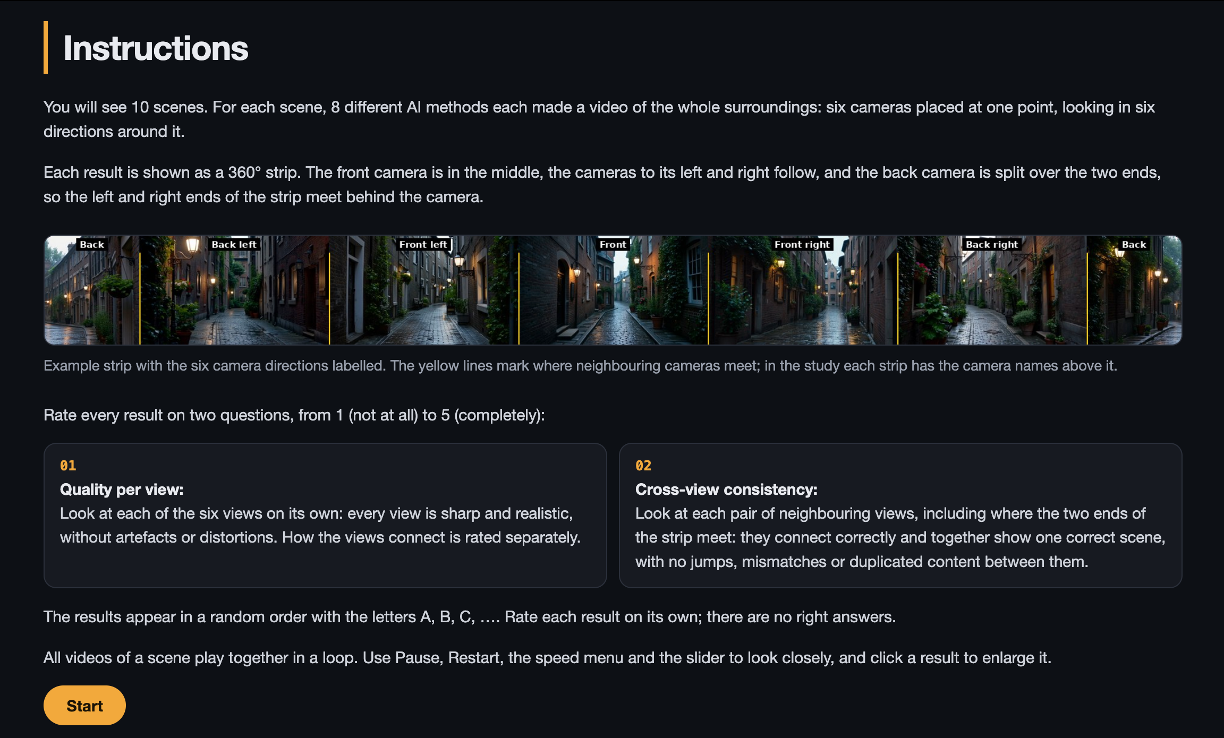} &
    \includegraphics[height=0.31\textwidth]{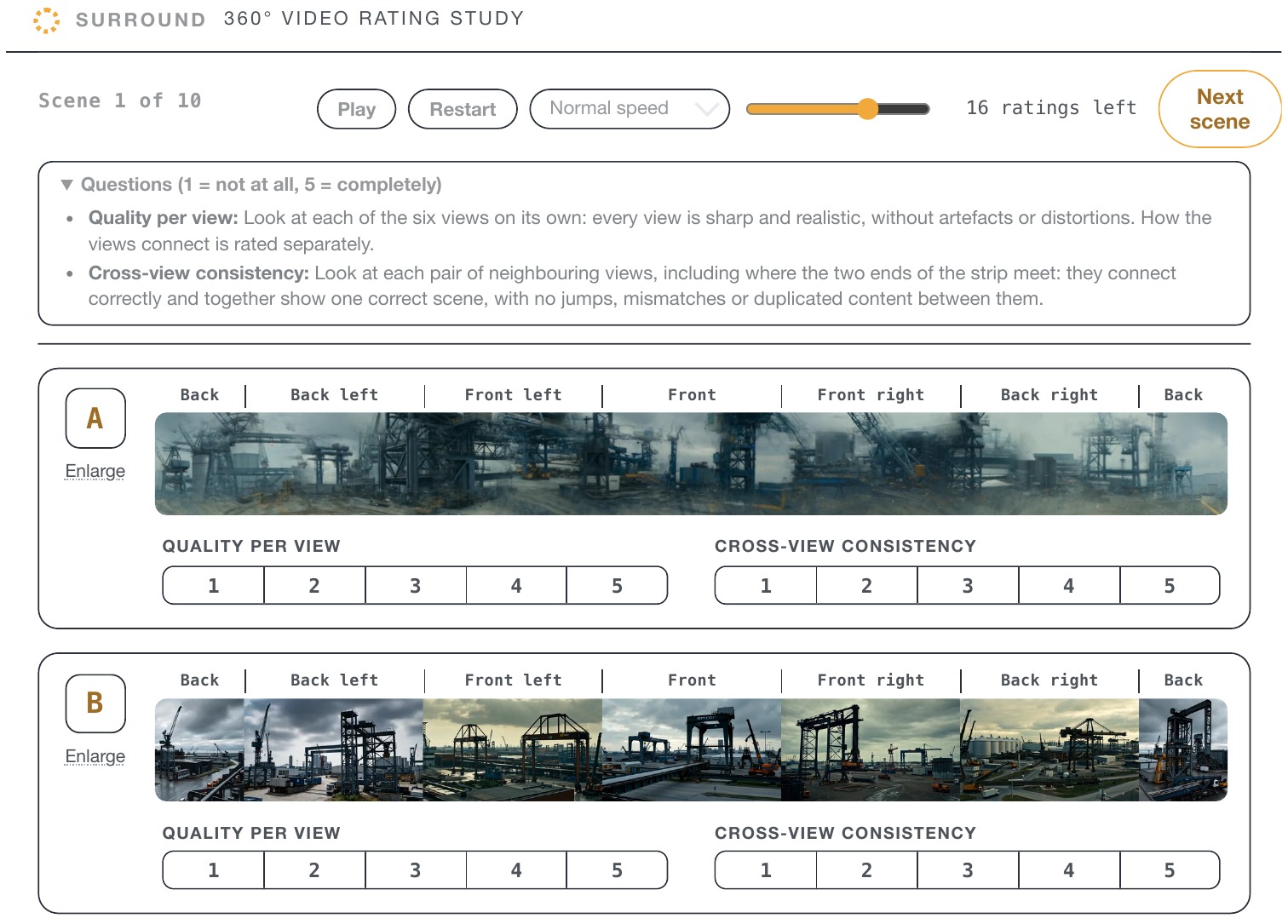} \\
    \small (a) Instructions page & \small (b) Rating page, top \\
  \end{tabular}
  \caption{\textbf{User study interface.} (a) The instructions, with a labelled example strip and the two questions. (b) A rating page: the eight results of one scene in a random order, labelled A--H, each strip with its camera names, rated from 1 to 5 on both questions; the playback controls and the questions stay at the top.}
  \label{fig:suppl-user-study}
\end{figure*}

\paragraph{Clips and presentation.}
The study uses the clips of \mainref{tab:nooverlap}: the eight rig methods on the 60 VBench prompts of the no-overlap rig, with stock left out.
Each clip is shown as one $360^\circ$ strip of the six cameras in ring order, the front camera in the middle and the back camera split over the two ends, with the camera names above it (\cref{fig:suppl-user-study}).
All 49 frames play in a loop and in sync across the results of a scene, and a click enlarges a result to three quarters of the generated resolution.
The prompt is not shown: the two questions concern the views and how they connect, and text alignment is measured by the CLIP score.

\paragraph{Procedure.}
The study ran in the browser, voluntarily and anonymously, after a consent page and an instructions page (\cref{fig:suppl-user-study}a).
\chg{No ethics board reviewed the study: raters were anonymous volunteers who rated generated videos, no personal data was collected (only the ratings, the time spent on each page, and the browser window size), and raters could stop at any time.
The consent page stated these terms, and every rater accepted them before starting.}
The 60 prompts were split at random into six blocks of ten, and each new rater received the block with the fewest answers so far.
A page shows the eight results of one prompt in an order drawn anew for every rater and page, labelled A--H, under file names that do not reveal the method (\cref{fig:suppl-user-study}b); the prompt order is also random.
Each result is rated from 1 (not at all) to 5 (completely) on two questions:
\begin{itemize}
\item \emph{Quality per view.} ``Look at each of the six views on its own: every view is sharp and realistic, without artefacts or distortions. How the views connect is rated separately.''
\item \emph{Cross-view consistency.} ``Look at each pair of neighbouring views, including where the two ends of the strip meet: they connect correctly and together show one correct scene, with no jumps, mismatches or duplicated content between them.''
\end{itemize}
A page cannot be left before every result is rated.
On one random page per rater, one result was shown twice under different letters as an attention check; the two ratings differed by at most one point, so no rater was excluded.

\paragraph{Raters.}
Twenty raters took part, spending a median of under two minutes on a page.
Every prompt was rated by two to four raters (median three), which gives 183 ratings per method and question.
Agreement between raters, Krippendorff's $\alpha$ (interval) over the 480 prompt--method cells, is 0.57 for quality and 0.45 for consistency.

\paragraph{Statistics.}
\Cref{tab:suppl-user-study} gives each mean with its standard error and each paired difference from \ours{} with its 95\% interval, both from a bootstrap over raters (5000 resamples), since the ratings of one rater are not independent; the $p$-values are exact two-sided sign-flip tests on the 20 per-rater mean differences.
The two disagree only for PanoWan's consistency and LanPaint's per-view quality, whose intervals end 0.01 from zero while $p$ is 0.06 and 0.07; with 20 raters the bootstrap interval is the less conservative of the two, and we treat both differences as unresolved.
\ours{} is rated above the five other rig methods on per-view quality, and below the two overlap-editing methods, whose views stay close to independent stock views, by 0.21 (SyncTweedies, $p{=}0.002$) and 0.13 (LanPaint, $p{=}0.07$).
On consistency, \ours{} is rated above five methods ($p{<}0.001$) and above PanoWan by 0.25 ($p{=}0.06$); SpheRoPE is rated 0.19 higher, a difference the study cannot resolve ($p{=}0.23$), while \ours{}'s views are rated 1.21 points higher.
The Overall of \ours{} is 0.92, interval $[0.87, 0.96]$, against 0.72, $[0.67, 0.77]$, for SpheRoPE, and \ours{} ranks first in all 5000 bootstrap resamples.

\begin{table}[t]
   \centering
   \caption{\textbf{User study statistics}, 20 raters, 60 prompts, 183 ratings per method and question. Mean $\pm$ standard error (bootstrap over raters), and the paired difference \ours{} minus each method with its 95\% interval (bootstrap over raters) and the $p$-value of an exact sign-flip test over raters. $^\dagger$~fine-tuned.}
   \label{tab:suppl-user-study}
   \footnotesize
   \setlength{\tabcolsep}{2.5pt}
   \resizebox{\linewidth}{!}{%
   \begin{tabular}{l cc cc cc}
     \toprule
     & \multicolumn{2}{c}{Mean rating} & \multicolumn{2}{c}{\ours{} $-$ method, Qual.} & \multicolumn{2}{c}{\ours{} $-$ method, Cons.} \\
     \cmidrule(lr){2-3}\cmidrule(lr){4-5}\cmidrule(lr){6-7}
     Method & Qual. & Cons. & Diff. [95\% CI] & $p$ & Diff. [95\% CI] & $p$ \\
     \midrule
     SpheRoPE & 3.01$\pm$0.16 & 4.07$\pm$0.18 & $+1.21$ [0.93, 1.48] & $<$0.001 & $-0.19$ [$-0.42$, 0.04] & 0.23 \\
     SphereDiff & 1.87$\pm$0.14 & 2.34$\pm$0.22 & $+2.34$ [2.07, 2.58] & $<$0.001 & $+1.54$ [1.17, 1.89] & $<$0.001 \\
     PanoWan$^\dagger$ & 2.28$\pm$0.18 & 3.63$\pm$0.20 & $+1.93$ [1.64, 2.22] & $<$0.001 & $+0.25$ [0.01, 0.50] & 0.06 \\
     CubeComposer$^\dagger$ & 2.61$\pm$0.16 & 2.95$\pm$0.16 & $+1.60$ [1.36, 1.83] & $<$0.001 & $+0.93$ [0.67, 1.19] & $<$0.001 \\
     SyncTweedies & 4.42$\pm$0.13 & 1.63$\pm$0.20 & $-0.21$ [$-0.31$, $-0.10$] & 0.002 & $+2.25$ [1.60, 2.82] & $<$0.001 \\
     LanPaint & 4.34$\pm$0.16 & 1.68$\pm$0.21 & $-0.13$ [$-0.24$, $-0.01$] & 0.07 & $+2.20$ [1.55, 2.76] & $<$0.001 \\
     SynCamMaster$^\dagger$ & 3.19$\pm$0.22 & 1.60$\pm$0.20 & $+1.02$ [0.72, 1.33] & $<$0.001 & $+2.28$ [1.66, 2.83] & $<$0.001 \\
     \midrule
     \ours{} (ours) & 4.21$\pm$0.15 & 3.88$\pm$0.18 & -- & -- & -- & -- \\
     \bottomrule
   \end{tabular}}
\end{table}

\paragraph{AI raters.}
Claude Opus 5.5 and GPT-6.1 each rated all 60 prompts blind, in separate non-interactive sessions, with the same description of the strip, the same two questions and scale, and the results of a prompt in a random order labelled A--H.
They received still frames rather than video, the middle frame of every strip with an enlarged copy and the strip at frames 0, 24, and 48, so their ratings do not reflect flicker or motion.
Their means are in \mainref{tab:nooverlap}, each Overall normalized over the methods for that rater alone.
The two agree with the human means on the ranking of the eight methods (Spearman $\rho$ 1.00 and 0.97 for quality, 0.84 and 0.86 for consistency, for Opus and GPT), and order 92--94\% (quality) and 84--87\% (consistency) of the pairs of methods within a prompt as the human mean does.
They differ mainly on SpheRoPE's and PanoWan's consistency, which GPT rates 4.87--4.88 and Opus 3.48--3.57; both rank \ours{} first overall.

\end{document}